\documentclass{article}

\usepackage{microtype}
\usepackage{graphicx}
\usepackage{subcaption}
\usepackage{booktabs}
\usepackage{hyperref}
\usepackage{xurl}

\usepackage[preprint]{icml2027}

\usepackage{amsmath}
\usepackage{amssymb}
\usepackage{mathtools}
\usepackage{amsthm}
\usepackage[capitalize,noabbrev]{cleveref}
\usepackage{adjustbox}
\usepackage{colortbl}
\usepackage{enumitem}

\definecolor{oursfill}{RGB}{238,244,251}

\icmltitlerunning{PrefillViT: Understand Globally, Refine Selectively}

\begin{document}

\twocolumn[
  \icmltitle{PrefillViT: Understand Globally, Refine Selectively}

  \begin{icmlauthorlist}
    \icmlauthor{He Gaoxiang}{nudt}
    \icmlauthor{Zhu Bin}{nudt}
    \icmlauthor{Xie Bo}{nudt}
    \icmlauthor{Chen Yi}{nudt}
    \icmlauthor{Feng Xuanling}{nudt}
  \end{icmlauthorlist}

  \icmlaffiliation{nudt}{National University of Defense Technology, Changsha, China}
  \icmlkeywords{high-resolution vision transformers, semantic routing, KV cache, adaptive computation}

  \vskip 0.3in
]

% The ICML author command always adds angle brackets, even for an empty email.
\makeatletter
\def\icmlcorrespondingauthor@text{\ificmlshowauthors Zhu Bin\else Anonymous Author\fi}
\makeatother
\printAffiliationsAndNotice{}
\setcounter{footnote}{1}

\begin{abstract}
Deciding where high resolution pays off requires understanding the image, yet understanding itself consumes compute. We introduce \textbf{PrefillViT}, which decouples spatial resolution from semantic depth within one shared Vision Transformer. A full-depth coarse prefill pass uses $1/16$ of the dense attention pairs. It selects regions for refinement, caches context at every layer, and supplies final features elsewhere. A second pass refines the selected regions without recomputing unrefined tokens. Two findings emerge. First, \emph{semantic depth drives task-specific spatial allocation}. On the same COCO scenes, person and vehicle detectors have a mean refinement mask IoU of $0.231$ with full-depth routing, $0.429$ with half-depth routing, and $0.477$ when fine-tuning DVSP's CNN. In a separate token-matched comparison, PrefillViT leads DVSP with a frozen CNN by $2.18$--$2.44$ Box AP. Second, \emph{the value of reading coarse context varies across tasks, while write-back has little effect}. At fixed weights, omitting fine-to-coarse updates changes the primary metric by at most $0.5$ points across four tasks. Removing coarse context costs $7.61$ Box AP on COCO ($1.43$ after adaptation) and $0.23$ percentage points on ImageNet-1k with MAE-L. On EVA-02-B, PrefillViT at $1536^2$ gains $4.1$ $\mathrm{AP}_S$ and $1.2$ Box AP over dense $1024^2$ inference at similar detector latency. On EVA-02-L, it speeds up the detector $2.93\times$ before soft-NMS while retaining over $98\%$ of dense Box AP.

\end{abstract}

\section{Introduction}\label{sec:intro}

\begin{figure}[t]
\centering
\includegraphics[width=0.86\linewidth]{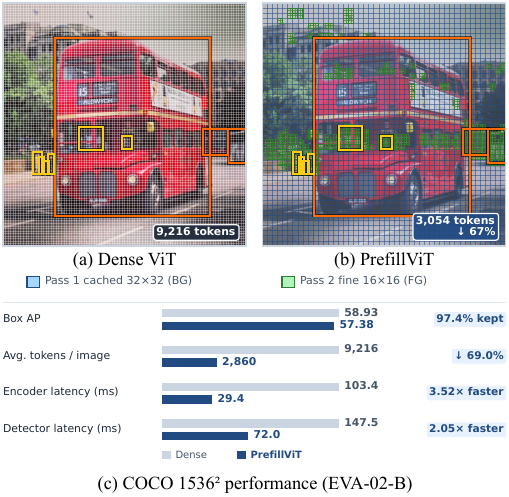}
\caption{\textbf{Selective refinement at $1536^2$.} (a) A dense ViT encodes all 9,216 patches. (b) PrefillViT retains coarse features (blue) and refines selected regions (green), yielding 3,054 tokens on COCO image 1584. (c) On EVA-02-B, it retains $97.4\%$ of dense Box AP and speeds up the encoder and detector by $3.52\times$ and $2.05\times$, respectively.}
\label{fig:teaser}
\end{figure}

A pedestrian and a parked car can both be salient in a street scene. A pedestrian detector may need high resolution to separate a distant person from the background, yet learn little from a sharper view of the car. Even for a single target class, a large nearby person may already be recognizable at low resolution. How can a model decide where to spend its next unit of computation before it has seen the scene in detail?

The question is particularly costly for Vision Transformers (ViTs)~\citep{dosovitskiy2021image,li2022vitdet,fang2023eva02}. At $1536^2$, a ViT with $16\times16$ patches processes 9,216 tokens. Doubling the patch width reduces the sequence length fourfold and the number of global attention pairs sixteenfold. This makes a full-depth view of the entire scene affordable. It also raises a second question. Once the model decides what to refine, how much of that coarse computation can it keep?

Existing methods make these decisions at different times (Table~\ref{tab:paradigms}). Pixel statistics~\citep{choudhury2026apt} and external routers~\citep{dvsp2026} select a grid before the ViT has computed any features. Token merging~\citep{bolya2023tome,norouzi2024algm,li2023ailurus} uses the ViT's own features after paying for dense early layers. Coarse-to-fine models~\citep{wang2021dvt,chen2023cfvit} can base decisions on deep features. In CF-ViT, however, the second stage processes even the regions that stay coarse.

\begin{table}[t]
\centering
\caption{\textbf{When is resolution allocated?} PrefillViT uses the same coarse computation for routing, context, and output.}
\label{tab:paradigms}
{\scriptsize
\renewcommand{\arraystretch}{0.86}
\setlength{\tabcolsep}{2.2pt}
\begin{adjustbox}{max width=\columnwidth}
\begin{tabular}{@{}lccl@{}}
\toprule
\textbf{Method} & \textbf{When} & \textbf{Decision basis} & \textbf{Cost / trade-off} \\
\midrule
APT~\citep{choudhury2026apt} & Before ViT & Local image stats & No task semantics \\
DVSP~\citep{dvsp2026} & Before ViT & External CNN & Separate router \\
Pruning / Merging & Mid-ViT & ViT semantics & Dense early blocks \\
CF-ViT~\citep{chen2023cfvit} & After Pass~1 & Deep coarse feats & Re-encodes unrefined \\
\rowcolor{oursfill}
\textbf{PrefillViT} & \textbf{After Pass~1} & \textbf{Coarse features} & \textbf{Refines selected regions only} \\
\bottomrule
\end{tabular}
\end{adjustbox}}
\end{table}

\begin{figure*}[t]
\centering
\includegraphics[width=0.78\textwidth]{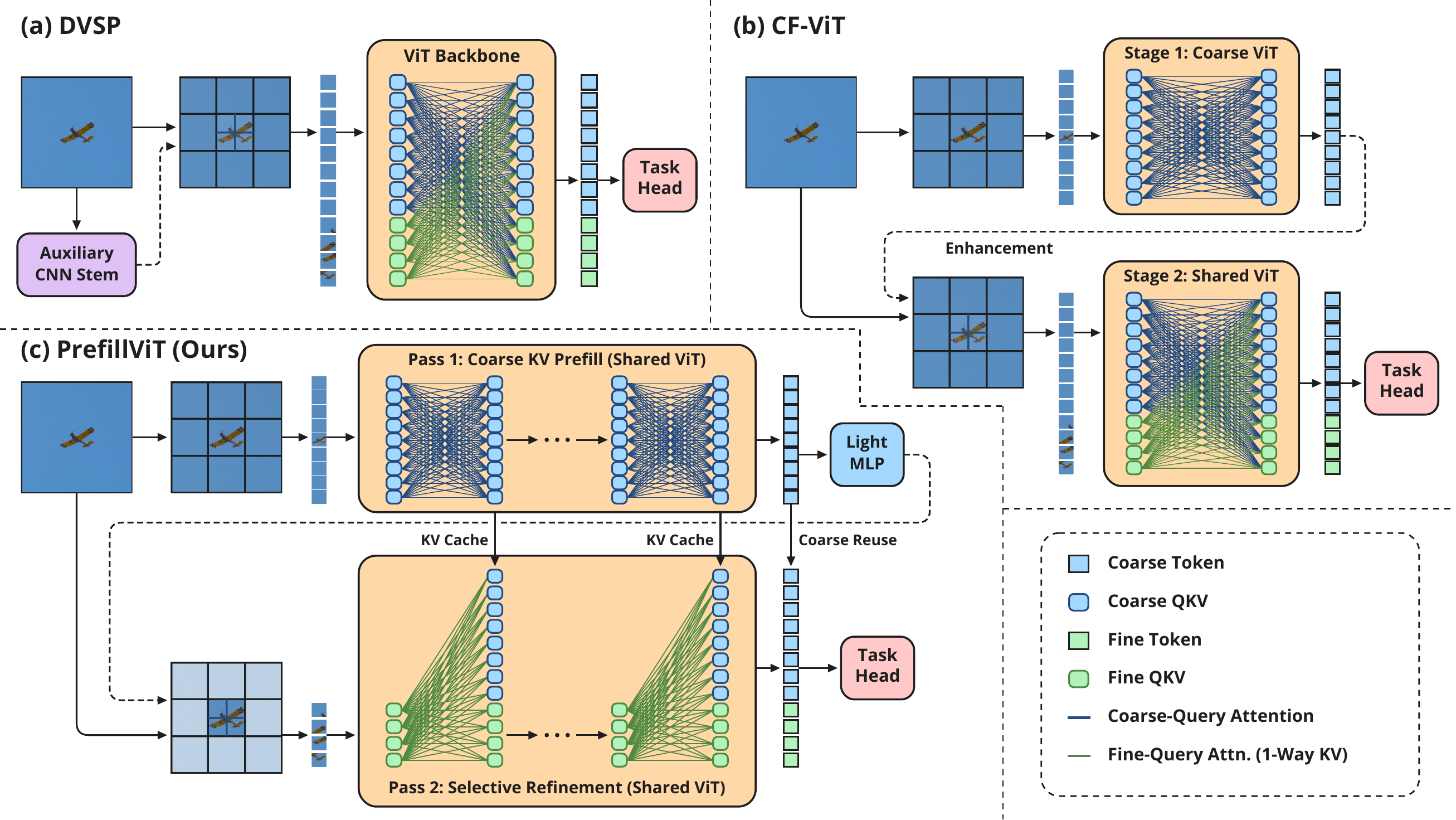}
\caption{\textbf{Three ways to refine an image.} (a) DVSP~\citep{dvsp2026} selects a mixed grid before the ViT runs. (b) CF-ViT~\citep{chen2023cfvit} selects regions from a coarse pass and processes the mixed grid again. (c) PrefillViT reuses coarse keys, values, and outputs. Only selected patches require new spatial queries.}
\label{fig:paradigms}
\end{figure*}

\textbf{PrefillViT} uses one shared ViT twice (Figures~\ref{fig:teaser} and~\ref{fig:paradigms}). The first pass processes the entire coarse grid at full depth. Its final features determine which regions to split and serve as the output everywhere else. Its intermediate keys and values supply context to fine queries at corresponding layers of the second pass. We call the first pass \emph{prefill} because it prepares the context needed for subsequent computation. The same work that informs a routing decision thus contributes directly to prediction.

\textbf{What determines the allocation?}
If routing follows generic saliency, detectors trained on the same images should refine similar regions even when the target classes change. Two independently trained vehicle detectors agree closely (mean mask IoU $0.847$), but a person detector and a vehicle detector overlap much less ($0.231$). The shared ViT lets the router use features shaped by detection. Moving the router from the final block to the middle nearly doubles cross-task overlap and weakens its ability to rank targets above distractors (Sec.~\ref{sec:selectivity}).

\textbf{What must be recomputed?}
In a bidirectional ViT, adding fine tokens can change every coarse state. We separate two directions of interaction. Fine queries can \emph{read} coarse context, and fine details can \emph{write back} to coarse tokens through recomputation. On COCO, coarse reads help small-object detection even after adapting a model to operate without them. Across detection, instance segmentation, semantic segmentation, and classification, omitting write-back changes intermediate features substantially but has little effect on accuracy (Sec.~\ref{sec:boundary}).

\textbf{Contributions.}
\begin{itemize}[leftmargin=1.3em,topsep=2pt,itemsep=2pt,parsep=0pt]
  \item We introduce PrefillViT, a shared two-pass encoder, and a differentiable relaxation that trains it to select regions for refinement and reuse coarse context at every layer.
  \item We show how routing depth affects task selectivity and isolate the contributions of reading and updating coarse context across tasks.
  \item We identify when selective refinement improves on uniform downsampling. On COCO, PrefillViT gains $4.1$ points of $\mathrm{AP}_S$ at similar detector latency (Sec.~\ref{sec:main}).
\end{itemize}

\section{Related Work}\label{sec:related}

\textbf{Choosing a spatial resolution.}
Hierarchical backbones organize computation into stages~\citep{liu2021swin,wang2021pvt,tang2022quadtree,chen2023autofocusformer,hatamizadeh2024fastervit}. Adaptive approaches can use low-resolution detections to select regions~\citep{yang2022querydet}, split a grid from image statistics~\citep{ronen2023quadformer,choudhury2026apt}, or change the sampling geometry~\citep{yin2025dart,aasan2025dhvt}. Learned discrete decisions often use straight-through or stochastic estimators~\citep{bengio2013estimating,yin2019ste,jang2017gumbel,maddison2017concrete}. DVSP~\citep{dvsp2026} instead represents a partition by differentiable virtual slots and scores regions with an external MobileNetV3~\citep{howard2019mobilenetv3}. We build on its slot representation. Our router reads the ViT's final coarse features, and our slots combine cached and newly computed keys and values at every layer.

\textbf{Reducing an existing sequence.}
Dynamic pruning and halting reduce the number of active tokens as depth increases~\citep{rao2021dynamicvit,yin2022avit,havtorn2023msvit}. ToMe~\citep{bolya2023tome} merges similar tokens and accounts for their size in attention. Related methods adapt merging, matching, and reconstruction to spatial outputs~\citep{norouzi2024algm,li2023ailurus,gong2025cubistmerge,lee2024dtem}. PrefillViT begins with a short sequence. Every selected fine patch then receives all layers of processing, and the output retains the regular grid expected by dense heads~\citep{li2022vitdet,eomt}.

\textbf{Coarse-to-fine inference and context reuse.}
DVT~\citep{wang2021dvt} cascades ViTs with increasing input resolution. CF-ViT~\citep{chen2023cfvit} uses coarse attention to select regions for a second pass over mixed-resolution tokens. WAVECLIP~\citep{kimhi2025waveclip} brings causal key--value caching~\citep{pope2023efficiently} to successive wavelet scales for classification. Our setting combines spatial selection with reuse inside a bidirectional encoder. It lets us test the cost of holding unrefined states fixed when new information arrives elsewhere in the image.

\section{Method}\label{sec:method}

PrefillViT shares the weights of an $L$-block ViT between a coarse pass over the entire image and a fine pass over selected patches. We describe sparse inference first, then show how to train both passes jointly.

\subsection{A Coarse Pass for Routing, Context, and Output}\label{sec:pass1}

\textbf{Patch hierarchy.}
Group the $H\times W$ fine patches into $R=HW/4$ non-overlapping parents. With a patch width of 16 pixels, each parent covers a $32\times32$ region. Let $f_{i,j}^{(0)}$ denote child $j\in\{1,\ldots,4\}$ of parent $i$. Following APT~\citep{choudhury2026apt} and DVSP~\citep{dvsp2026}, we apply the patch embedding to the half-resolution image and add a learned residual aggregated from the four children. A zero-initialized output projection makes the initial coarse token $c_i^{(0)}$ equal to the half-resolution embedding.

\textbf{Pass 1.}
All $R$ parents traverse the full encoder. A token-wise router $g_\phi$ (LayerNorm, linear, GELU, linear) maps the final state of each parent to a scalar. At every layer $\ell$ we retain its attention keys and values, including any rotary position encoding applied to the keys~\citep{su2021roformer}. This gives
\begin{align}
  \alpha_i &= g_\phi(c_i^{(L)})\in\mathbb R,\label{eq:self_router}\\
  \mathcal M_c^{(\ell)} &= \{(K_{c,i}^{(\ell)}, V_{c,i}^{(\ell)})\}_{i=1}^R.\label{eq:kv_cache}
\end{align}
We split parent $i$ when $b_i=\mathbf{1}[\alpha_i\geq 1/2]=1$. The split fraction $\rho=R^{-1}\sum_i b_i$ varies with the image. No separate predictor sets an image-level budget.

\textbf{Pass 2.}
Only the $4\rho R$ selected children issue new spatial queries. At layer $\ell$ the keys and values consist of those children's current representations and the entries of $\mathcal M_c^{(\ell)}$ for unsplit parents. A split parent contributes its four children exactly once. Its coarse key is excluded. Unsplit parents incur no new projections, queries, or feed-forward updates. Non-spatial tokens such as class tokens, registers, and task queries participate according to the backbone's attention pattern.

In global attention, each fine query has access to all unsplit parents. In the local blocks of EVA-02~\citep{fang2023eva02}, the coarse window has half the side length in tokens and covers the same image region as its fine counterpart. Fine queries then read only keys within that window. We restore the $H\times W$ grid for dense prediction by placing each refined feature at its original location and broadcasting $c_i^{(L)}$ over the four sites of each unsplit parent.

\textbf{Two directions of information flow.}
Coarse states influence fine queries through the cached keys and values (\emph{coarse read}). For fine tokens to influence unsplit states in turn (\emph{write-back}), we would have to recompute the latter on the mixed grid. PrefillViT omits this update. Its outputs can therefore differ from a bidirectional pass over the same partition. Section~\ref{sec:boundary} measures the two effects separately.

\subsection{Training with Blended Keys and Values}\label{sec:pass2}

A hard split changes the sequence length and blocks gradients to the router. We extend the four virtual slots of DVSP~\citep{dvsp2026} to the layer-wise cache. During training, every parent occupies four slots. We interpolate the initial embedding and position of each slot between parent and child with coefficient $\alpha_i$. At each layer, we also interpolate the key and value \emph{after} positional encoding. With $Z=(K,V)$, the layer update is
\begin{align}
 \widetilde Z_{i,j}&=(1-\alpha_i)Z_{c,i}+\alpha_i Z_{f,i,j}, \label{eq:slot_blend}\\
 m_i&=\max\{(1+3\alpha_i)/4,10^{-8}\},\nonumber\\
 s_{i,j}(q)&=\frac{q^\top\widetilde K_{i,j}}{\sqrt{d_h}}+\log m_i .\label{eq:slot_attn}
\end{align}
Here $d_h$ is the head dimension. Each query averages the values $\widetilde V$ with softmax weights computed from $s$. The mass term controls how much a parent contributes when its four keys coincide.

\textbf{Agreement at binary decisions.}
At $\alpha_i=1$ the slots are ordinary child keys and values of unit mass. At $\alpha_i=0$ each slot contains the same cached pair with mass $1/4$. Their combined contribution to both the numerator and denominator of attention equals that of one cached pair of unit mass. The unused child states never enter another query's key or value at any layer. Since the remaining operations are token-wise, the active states agree with sparse execution by induction. This identity concerns binary decisions. The accuracy change from thresholding continuous scores is an empirical question (Sec.~\ref{sec:ablations}).

\textbf{Learning the partition.}
We blend the two output paths and penalize the magnitude of each routing score.
\begin{align}
 y_{i,j}&=(1-\alpha_i)c_i^{(L)}+\alpha_i f_{i,j}^{(L)},\nonumber\\
 \mathcal L&=\mathcal L_{\mathrm{task}}(y)+
 \frac{\lambda(t)}{R}\sum_{i=1}^R|\alpha_i|.\label{eq:loss}
\end{align}
Zero weights and unit bias in the last router layer initialize the model at the dense endpoint. Scores remain unconstrained. On $[0,1]$ the derivative of $\log m_i$ is $3/(1+3\alpha_i)$, so this gradient path remains active even at initialization. Gradients also flow through the cache into Pass~1. At binary decisions the penalty is exactly $\lambda(t)\rho$. The continuous objective encourages sparse refinement without prescribing which objects deserve detail.

\subsection{When Does Reuse Save Computation?}\label{sec:complexity}

The mixed grid contains $(1+3\rho)R$ visual tokens. The number processed by the projection and feed-forward layers differs because the two passes overlap on split parents (Table~\ref{tab:complexity}).

\begin{table}[t]
\centering
\caption{\textbf{Per-layer cost at a fixed split fraction $\rho$.} Counts include both passes. Attention pairs assume global attention and exclude non-spatial tokens.}
\label{tab:complexity}
{\scriptsize
\renewcommand{\arraystretch}{0.88}
\setlength{\tabcolsep}{3.0pt}
\begin{adjustbox}{max width=\columnwidth}
\begin{tabular}{@{}lccc@{}}
\toprule
\textbf{Method} & \textbf{Router} & \textbf{FFN / QKV} & \textbf{Attn ($\times R^{2}$)} \\
\midrule
Dense ViT & None & $4R$ & $16$ \\
CF-ViT~\citep{chen2023cfvit} & CLS attention & $(2 + 3\rho)R$ & $1 + (1 + 3\rho)^{2}$ \\
DVSP~\citep{dvsp2026} & MobileNetV3 & $(1 + 3\rho)R$ & $(1 + 3\rho)^{2}$ \\
\rowcolor{oursfill}
\textbf{PrefillViT} & \textbf{Pass~1 MLP} & $(1 + 4\rho)R$ & $1 + 4\rho(1 + 3\rho)$ \\
\bottomrule
\end{tabular}
\end{adjustbox}}
\end{table}

Compared with recomputing the mixed grid, reuse saves $(1-\rho)R$ token updates and $(1-\rho)(1+3\rho)R^2$ global attention pairs per layer. Compared with single-pass DVSP, PrefillViT processes $\rho R$ extra tokens but forms fewer attention pairs when $0<\rho<2/3$. For width $d$, counting a multiply-add as two FLOPs, the differences (PrefillViT minus DVSP) are
\begin{align}
 \Delta_{\mathrm{pairs}} &= \rho(3\rho-2)R^2,\nonumber\\
 \Delta_{\mathrm{FLOPs}} &= 4\rho Rd[(3\rho-2)R+6d].\label{eq:crossover}
\end{align}
Thus the transformer alone saves FLOPs over DVSP only for $0<\rho<2/3-2d/R$ under global attention. Appendix~\ref{app:complexity} gives a worked example and the effect of local windows. We measure complete encoders separately to include routing and grid reconstruction.

\section{Experiments}\label{sec:experiments}

We ask what determines the refinement mask, how much cross-scale communication prediction needs, and when the savings translate into lower latency. We then examine the training choices that enable sparse inference.

\subsection{Experimental Setup}\label{sec:setup}

We evaluate detection and instance segmentation on COCO~\citep{lin2014coco} with EVA-02-B/L, semantic segmentation on ADE20K~\citep{zhou2017ade20k} and Cityscapes~\citep{cordts2016cityscapes} with EoMT-L, and ImageNet-1k classification~\citep{deng2009imagenet} with MAE-B/L~\citep{he2022mae}. Our default adaptation schedule is one epoch from a dense checkpoint. Cityscapes uses four epochs and the specialized COCO detectors use ten epochs on a subset (Appendices~\ref{app:repro} and~\ref{app:selectivity}). All binary evaluations use $\alpha_i\geq0.5$. We vary the training penalty to obtain different operating points.

\begin{figure*}[t]
\centering
\includegraphics[width=0.93\textwidth]{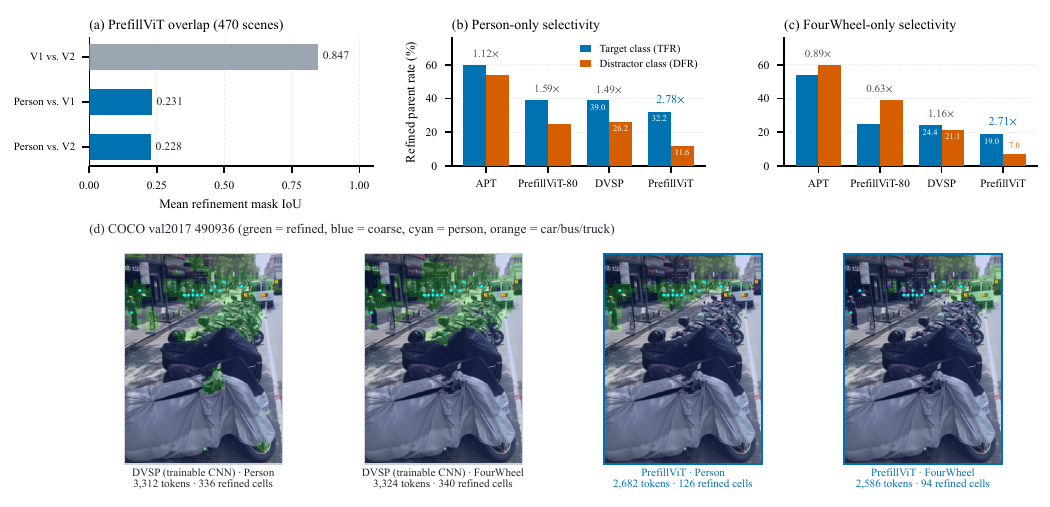}
\caption{\textbf{How refinement changes with the detection target.} (a) Mean mask IoU on 470 scenes. V1 and V2 are two FourWheel training seeds. (b,c) Target and distractor fine rates (TFR, DFR) measure the fraction of parent cells refined inside each group's boxes. Labels give TFR/DFR. PrefillViT-80 detects all 80 COCO classes. PrefillViT and DVSP use separate detectors for each task. (d) Their masks on the same scene. DVSP uses a trainable MobileNetV3 trunk.}
\label{fig:task_selectivity}
\end{figure*}

\textbf{Evaluation.}
All detectors in the task selectivity study (Sec.~\ref{sec:selectivity}) use the trainer's COCO evaluator. All other COCO AP results use official soft-NMS with zero score threshold. Tokens count the final visual partition, $R(1+3\rho)$. Relative encoder FLOPs (rFLOPs) include both passes where applicable and exclude prediction heads. We use PyTorch's \texttt{FlopCounterMode} on 64 COCO images and analytic block counts on segmentation (Appendix~\ref{app:repro}). Unless specified, COCO latency is the mean over 64 images on a TITAN RTX at batch size one in FP16, using fused CuTe kernels and excluding soft-NMS.

\subsection{Semantic Depth and Task-Specific Allocation}\label{sec:selectivity}

We train separate detectors for people and for cars, buses, and trucks (FourWheel). Both see the same 11,171 COCO images containing both groups, with different labels and output classes. We repeat this comparison with dense EVA-02-B, DVSP, and PrefillViT at $1536^2$, each with a fresh region proposal network and a trainable ViT.

\textbf{What changes when the target changes?}
We measure the intersection over union (IoU) of refinement masks on 470 held-out scenes containing both groups.

APT~\citep{choudhury2026apt} selects cells by local image entropy. We filter the predictions of a single 80-class detector (\mbox{PrefillViT-80}) by category after inference. Each control therefore uses the same mask for both tasks (IoU $=1$).

PrefillViT gains selectivity mainly by leaving distractors coarse. On both tasks it refines a smaller fraction of target cells than DVSP, yet cuts the distractor fine rate by more than half (Figure~\ref{fig:task_selectivity}b--d). The effect of supervision exceeds seed variation. On 468 of 470 scenes, overlap between the two FourWheel masks exceeds their mean overlap with the person mask (Figure~\ref{fig:task_selectivity}a, Appendix~\ref{app:selectivity}).

Sharing the ViT gives the router direct access to the features the detector uses to distinguish targets from distractors. At an unsplit site the coarse state itself feeds the detection head, so the detection loss directly shapes the representation used for routing.

\begin{table}[t]
\centering
\caption{\textbf{Routing depth and CNN controls.} AUROC measures how well scores rank targets above distractors. IoU and AUROC use the same 470 scenes. AP uses the full validation set. Token counts appear in Table~\ref{tab:app_task_acc}.}
\label{tab:selectivity_controls}
{\scriptsize
\renewcommand{\arraystretch}{0.86}
\setlength{\tabcolsep}{2.4pt}
\begin{adjustbox}{max width=\columnwidth}
\begin{tabular}{@{}lccccc@{}}
\toprule
 & & \multicolumn{2}{c}{Raw-$\alpha$ AUROC$\uparrow$} & \multicolumn{2}{c}{Box AP} \\
\cmidrule(lr){3-4} \cmidrule(lr){5-6}
Router & IoU$\downarrow$ & Person & 4-Wheel & Person & 4-Wheel \\
\midrule
DVSP (frozen CNN) & 0.615 & 0.554 & 0.582 & 64.54 & 60.78 \\
DVSP (trainable CNN) & 0.477 & 0.607 & 0.629 & 64.45 & 60.32 \\
DVSP (frozen, token-matched) & 0.437 & 0.569 & 0.593 & 62.52 & 58.79 \\
PrefillViT (Block~6) & 0.429 & 0.624 & 0.634 & 64.57 & 61.12 \\
\rowcolor{oursfill}
\textbf{PrefillViT (Block~12)} & \textbf{0.231} & \textbf{0.721} & \textbf{0.752} & \textbf{64.70} & \textbf{61.23} \\
\bottomrule
\end{tabular}
\end{adjustbox}}
\end{table}

\begin{figure*}[t]
\centering
\includegraphics[width=0.96\textwidth]{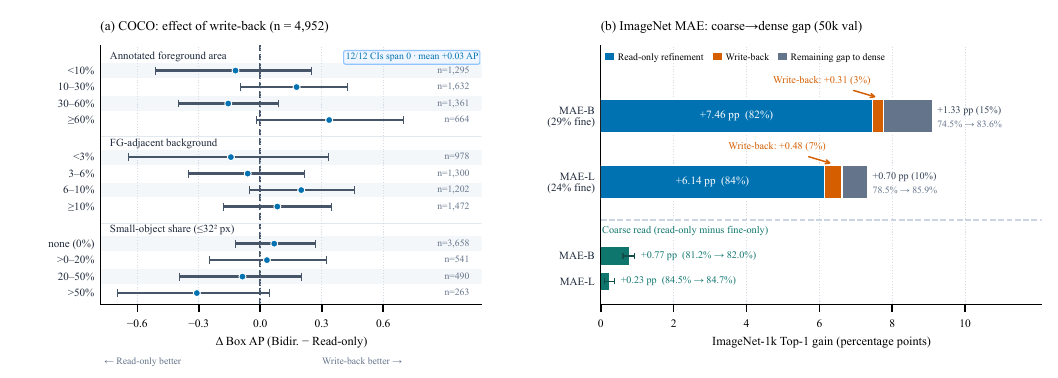}
\caption{\textbf{The two directions of cross-scale interaction.} (a) Mean per-image Box AP differences on COCO. All 12 bootstrap intervals include zero. (b) On ImageNet-1k, read-only refinement recovers $82$--$84\%$ of the coarse-to-dense gap. The lower panel isolates the contribution of coarse reads within that gain.}
\label{fig:direction}
\end{figure*}

\textbf{Does sharing early features suffice?}
We move the router input from Block~12 to Block~6 while keeping the full coarse pass and training recipe fixed. Cross-task overlap nearly doubles (Table~\ref{tab:selectivity_controls}), but denser masks can also increase overlap. To separate ranking from mask density, we ask how often a target cell outscores a distractor in the same image. The deeper features improve this probability by about ten percentage points on both tasks, before thresholding. The later blocks help the router decide which cells to prioritize.

\textbf{Can a separate CNN learn the same preference?}
Fine-tuning DVSP's MobileNetV3 improves both rankings, yet its vehicle detector still refines people almost as often as vehicles (Figure~\ref{fig:task_selectivity}c). Its proposals already discriminate well between the two groups (Appendix~\ref{app:selectivity}). The CNN must choose patches before the ViT runs and receives detection feedback only through those choices. With such indirect supervision, 931 updates may be too few to adapt pretrained features that respond to both groups.

Restricting the number of splits also leaves a gap. Raising $\lambda$ to 1 for frozen-CNN DVSP nearly matches PrefillViT's token counts, but its rankings remain weak and it trails by $2.18$ Box AP on people and $2.44$ on vehicles.

\textbf{How many tokens does specialization save?}
Across 5,000 images the person and vehicle specialists use $11.5\%$ and $16.3\%$ fewer visual tokens than PrefillViT-80 at similar Box AP (Table~\ref{tab:app_task_acc}). The vehicle detector can skip refinement altogether on $30.5\%$ of person-only scenes, compared with $3.38\%$ of vehicle-only scenes for the person detector (Table~\ref{tab:app_task_stress}).

\subsection{How Much Bidirectionality Is Needed?}\label{sec:boundary}

We hold the weights and partition fixed and compare three ways to run Pass~2. \emph{Fine only} removes the cached keys and values but keeps the coarse outputs for unsplit regions. \emph{Read only} restores the cache. \emph{Full recomputation} updates the entire mixed grid. The first difference measures the value of reading context. The second measures the effect of allowing write-back.

\begin{table}[t]
\centering
\caption{\textbf{Reading and updating context on COCO.} EVA-02-B at $1536^2$ with approximately 2,900 visual tokens. Deltas use read-only inference as the reference. The adapted fine-only model starts from that checkpoint.}
\label{tab:direction}
{\scriptsize
\renewcommand{\arraystretch}{0.84}
\setlength{\tabcolsep}{2.2pt}
\begin{adjustbox}{max width=\columnwidth}
\begin{tabular}{@{}lccccc@{}}
\toprule
Pass-2 attention & AP & $\text{AP}_{S}$ & Mask & rFLOPs & $\Delta$AP \\
\midrule
\multicolumn{6}{@{}l@{}}{\emph{Same checkpoint, inference switch}} \\
None (fine only) & 49.77 & 26.06 & 42.53 & 21.0\% & $-7.61$ \\
\rowcolor{oursfill}
\textbf{Read-only (PrefillViT)} & \textbf{57.38} & \textbf{40.64} & \textbf{48.56} & \textbf{21.8\%} & -- \\
Full recompute & 57.27 & 40.57 & 48.58 & 36.4\% & $-0.11$ \\
\midrule
\multicolumn{6}{@{}l@{}}{\emph{Additional training comparisons}} \\
Fine only (adapted) & 55.95 & 38.90 & 47.52 & 21.6\% & $-1.43$ \\
Full (retrained) & 57.54 & 40.53 & 48.81 & 36.5\% & $+0.16$ \\
\bottomrule
\end{tabular}
\end{adjustbox}}
\end{table}

\begin{table}[t]
\centering
\caption{\textbf{Same weights and partition.} Coarse read is read-only minus fine-only performance. Write-back is full recomputation minus read-only. MAE uses the original dense weights. Dashes indicate unmeasured effects.}
\label{tab:same_weights_bidir}
{\scriptsize
\setlength{\tabcolsep}{3.0pt}
\begin{adjustbox}{max width=\columnwidth}
\begin{tabular}{@{}lcc@{}}
\toprule
Task (metric) & Read & Write-back \\
\midrule
COCO Detection (Box AP) & $+7.61$ & $-0.11$ \\
COCO Instance Seg.\ (Mask AP) & $+6.03$ & $+0.02$ \\
ImageNet MAE-B (Top-1 pp) & $+0.77$ & $+0.31$ \\
ImageNet MAE-L (Top-1 pp) & $+0.23$ & $+0.48$ \\
ADE20K EoMT-L (mIoU) & -- & $+0.32$ \\
Cityscapes EoMT-L (mIoU) & -- & $-0.19$ \\
\bottomrule
\end{tabular}
\end{adjustbox}}
\end{table}

\textbf{Small objects remain sensitive to context after adaptation.}
A fine query on a small object may have few refined neighbors. Reading the cache lets it use the surrounding scene even when those neighbors stay coarse. Removing this access costs $7.61$ Box AP, but the abrupt switch also changes the inputs to attention (Table~\ref{tab:direction}). An extra epoch of fine-only adaptation with the router head frozen closes most of the gap. The remaining $1.43$ Box AP gap is larger for small objects ($1.74$ AP versus $0.11$ on large objects), consistent with a greater need for context when few fine patches cover the object.

\textbf{Updating context offers little return on COCO.}
If coarse sites needed fresh detail from nearby objects, write-back should help most in scenes with more background close to object boundaries. We find no consistent benefit even in that group (Figure~\ref{fig:direction}a). One concern is that the checkpoint learned to use a fixed cache. Training with write-back directly still gains only about $0.1$ Box AP over three seeds and $0.2$ after three epochs. Reusing the coarse states saves about $40\%$ of encoder FLOPs.

\begin{table*}[t]
\centering
\caption{\textbf{COCO detection and instance segmentation.} Inputs are $1536^2$ unless marked. Latency covers the detector through the prediction heads and excludes soft-NMS. Dense $1024^2$ was timed in a separate session. $^\star$Final-block count. $^\dagger$Adapted CF-ViT. $^{\S}$One-epoch DVSP-L. Appendix~\ref{app:repro} gives an additional $\lambda=0.15$ result.}
\label{tab:coco_highres}
{\footnotesize
\renewcommand{\arraystretch}{0.94}
\setlength{\aboverulesep}{1.2pt}
\setlength{\belowrulesep}{1.2pt}
\setlength{\tabcolsep}{4.0pt}
\begin{adjustbox}{max width=\textwidth}
\begin{tabular}{@{}lccccccc@{}}
\toprule
Method & Selection & Tokens & Enc.\ rFLOPs & Box AP & $\text{AP}_{S}$ & Mask AP & Latency (ms) \\
\midrule
\multicolumn{8}{@{}l@{}}{\emph{EVA-02-B ($1536^{2}$, 9,216 dense tokens, with uniform downsampling controls)}} \\
Dense ($1536^{2}$) & None & 9,216 & 100.0\% & 58.93 & 42.09 & 50.69 & 147.5 \\
Dense ($928^{2}$) & None & 3,364 & 26.6\% & 55.14 & 34.91 & 46.05 & -- \\
Dense ($1024^{2}$) & None & 4,096 & 32.8\% & 56.21 & 36.51 & 47.23 & 67.3 \\
Dense ($1056^{2}$) & None & 4,356 & 42.4\% & 56.34 & 36.26 & 47.46 & -- \\
APT~\citep{choudhury2026apt} & Entropy & $\approx$3,300 & 25.9\% & 56.09 & 38.26 & 47.98 & -- \\
DART-Flow~\citep{yin2025dart} & Learned & $\approx$3,300 & 25.7\% & 54.57 & 34.41 & 45.99 & -- \\
DART-Grid~\citep{yin2025dart} & Learned & $\approx$3,300 & 25.7\% & 54.91 & 34.19 & 46.25 & -- \\
ToMe~\citep{bolya2023tome} & Merging & 2,952\textsuperscript{$\star$} & 54.3\% & 55.94 & 37.28 & 47.15 & -- \\
DVSP~\citep{dvsp2026} & MobileNetV3 & $\approx$3,300 & 25.4\% & 57.72 & 41.00 & 49.44 & 83.0 \\
CF-ViT\textsuperscript{$\dagger$}~\citep{chen2023cfvit} & Pass~1 heuristic & 2,862 & 35.9\% & 53.57 & 33.81 & 44.61 & -- \\
Bidir.\ two-pass control & Pass~1 MLP & 2,861 & 36.5\% & 57.54 & 40.53 & 48.81 & 86.4 \\
\rowcolor{oursfill}
\textbf{PrefillViT (Ours, $\lambda = 0.30$)} & \textbf{Pass~1 MLP} & \textbf{2,860} & \textbf{21.8\%} & \textbf{57.38} & \textbf{40.64} & \textbf{48.56} & \textbf{72.0} \\
\rowcolor{oursfill}
\textbf{PrefillViT (Ours, $\lambda = 0.20$)} & \textbf{Pass~1 MLP} & \textbf{2,981} & \textbf{23.4\%} & \textbf{57.47} & \textbf{41.25} & \textbf{48.70} & \textbf{72.6} \\
\rowcolor{oursfill}
\textbf{PrefillViT (Ours, $\lambda = 0.10$)} & \textbf{Pass~1 MLP} & \textbf{3,314} & \textbf{28.0\%} & \textbf{57.67} & \textbf{40.56} & \textbf{48.90} & \textbf{76.7} \\
\midrule
\multicolumn{8}{@{}l@{}}{\emph{EVA-02-L ($1536^{2}$, 9,216 dense tokens)}} \\
Dense ($1536^{2}$) & None & 9,216 & 100.0\% & 61.49 & 44.78 & 52.48 & 343.7 \\
ToMe~\citep{bolya2023tome} & Merging & 2,736\textsuperscript{$\star$} & 57.1\% & 59.66 & 41.64 & 50.53 & -- \\
DVSP\textsuperscript{\S}~\citep{dvsp2026} & MobileNetV3 & 3,176 & 25.7\% & 59.71 & 42.22 & 50.52 & 127.4 \\
CF-ViT\textsuperscript{$\dagger$}~\citep{chen2023cfvit} & Pass~1 heuristic & 2,793 & 40.8\% & 57.73 & 38.36 & 48.33 & -- \\
Bidir.\ two-pass control & Pass~1 MLP & 2,791 & 40.7\% & 60.33 & 44.15 & 51.53 & 155.2 \\
\rowcolor{oursfill}
\textbf{PrefillViT (Ours, $\lambda = 0.30$)} & \textbf{Pass~1 MLP} & \textbf{2,744} & \textbf{22.9\%} & \textbf{60.36} & \textbf{44.30} & \textbf{51.40} & \textbf{117.1} \\
\bottomrule
\end{tabular}
\end{adjustbox}}
\end{table*}

\textbf{Which result transfers?}
Write-back has a small effect across tasks. At fixed weights, its magnitude stays within half a point on the primary metrics across four tasks (Table~\ref{tab:same_weights_bidir}). The relative value of the two directions can reverse. MAE-L gains more from write-back than from coarse reads ($0.48$ versus $0.23$ Top-1 points). Most of its improvement over a coarse grid comes from processing fine patches themselves (Figure~\ref{fig:direction}b). We isolate reads only on COCO and ImageNet.

\textbf{Why can the detector reuse coarse states?}
The head can attenuate changes in its inputs. On COCO, skipping write-back changes unrefined features by $15.3\%$ in relative $L_2$ norm, yet box logits change by $2.4\%$ on average (Appendix~\ref{app:cache_drift}). Changing the readout on the same MAE-B features also changes the benefit of write-back. Pooling all spatial tokens gives updated coarse sites a direct path to the prediction that pooling only refined tokens removes (Table~\ref{tab:app_readout}).

\subsection{High-Resolution Inference}\label{sec:main}

\textbf{Where is high resolution worth keeping?}
Downsampling removes detail everywhere, including the few patches that may cover a small object. Selective refinement preserves access to that detail. On EVA-02-B, the gain over dense $1024^2$ is especially pronounced for small objects ($+4.1$ $\mathrm{AP}_S$ versus $+1.2$ Box AP overall) at similar detector latency ($72.0$ versus $67.3$ ms, Table~\ref{tab:coco_highres}). Dense $1536^2$ still leads by $1.55$ Box AP but takes twice as long.

\begin{figure*}[t]
\centering
\includegraphics[width=0.76\textwidth]{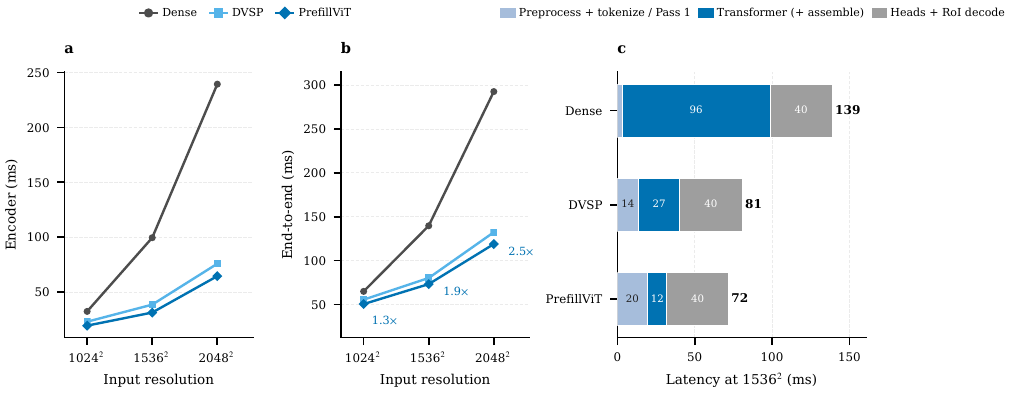}
\caption{\textbf{Resolution scaling on EVA-02-B.} Median single-frame encoder and detector latency in a separate resolution sweep. The $1536^2$ breakdown shows why fixed head costs limit detector speedup.}
\label{fig:latency_scaling}
\end{figure*}

\textbf{Why does reuse reduce latency?}
Two detectors can produce almost identical token counts yet spend very different amounts of time on them. The bidirectional control processes every surviving coarse site twice. With the same fused first pass, skipping those updates roughly halves second-pass transformer time on both B and L. The detector speedups over this control are $1.20\times$ and $1.33\times$. The order by FLOPs can also differ from the order by latency. At about 3,300 tokens, PrefillViT-B uses more encoder FLOPs than DVSP but runs faster at similar Box AP (Appendix~\ref{app:repro}).

\textbf{What limits the speedup?}
The detector still reconstructs a full grid for the prediction heads. Once the B encoder takes just $29.4$ ms, most of the $72.0$ ms goes to work outside it. Larger backbones and higher resolutions leave more time to save in the encoder. On L the detector runs $2.93\times$ faster than dense inference while retaining over $98\%$ of Box AP. In a separate B sweep the speedup grows from $1.3\times$ at $1024^2$ to $2.5\times$ at $2048^2$ (Figure~\ref{fig:latency_scaling}).

\begin{table}[t]
\centering
\caption{\textbf{ADE20K with EoMT-L.} The upper group compares one-epoch methods near $60\%$ encoder FLOPs. The final pair matches token counts. $^\dagger$Published DVSP result is 58.53. $^\ddagger$Adapted CF-ViT. $^{\S}$Full recomputation.}
\label{tab:ade20k}
{\scriptsize
\renewcommand{\arraystretch}{0.80}
\setlength{\aboverulesep}{1.0pt}
\setlength{\belowrulesep}{1.0pt}
\setlength{\tabcolsep}{2.5pt}
\begin{adjustbox}{max width=\columnwidth}
\begin{tabular}{@{}lcccc@{}}
\toprule
Method & mIoU & Thing & Stuff & Enc.\ rFLOPs \\
\midrule
Dense $518^{2}$ & 59.03 & 61.95 & 53.19 & 100.0\% \\
APT~\citep{choudhury2026apt} & 55.42 & 57.54 & 51.17 & 60.2\% \\
ALGM~\citep{norouzi2024algm} & 56.68 & 59.37 & 51.29 & 57.4\% \\
AiluRus~\citep{li2023ailurus} & 56.94 & 59.60 & 51.63 & 60.2\% \\
DVSP\textsuperscript{$\dagger$}~\citep{dvsp2026} & 58.05 & 61.15 & 51.85 & 59.0\% \\
CF-ViT\textsuperscript{$\ddagger$}~\citep{chen2023cfvit} & 56.08 & 58.59 & 51.04 & 59.1\% \\
\rowcolor{oursfill}
\textbf{PrefillViT ($\lambda = 5.65$)} & \textbf{58.52} & 61.69 & 52.18 & 60.2\% \\
\midrule
Bidir.\ two-pass control\textsuperscript{\S} & 59.12 & 62.10 & 53.16 & 83.4\% \\
\rowcolor{oursfill}
\textbf{PrefillViT ($\lambda = 3.5$)} & \textbf{58.68} & 61.85 & 52.34 & 71.7\% \\
\bottomrule
\end{tabular}
\end{adjustbox}}
\end{table}

\textbf{When does downsampling suffice?}
On ADE20K, the half-point mIoU gain over one-epoch DVSP disappears against the interpolated dense curve at the same encoder FLOPs (Table~\ref{tab:ade20k}). On Cityscapes, selective refinement gains $1.1$ mIoU over dense $736^2$ at similar FLOPs, yet every timed downsampled model runs faster (Appendix~\ref{app:cross_task}). A compute budget and a latency budget can therefore favor different choices on the same dataset.

\subsection{Mechanism Ablations}\label{sec:ablations}

\begin{table}[t]
\centering
\caption{\textbf{COCO ablations on EVA-02-B.} Each variant changes one aspect of the $\lambda=0.30$ model. The end-to-end fine-only variant learns its own routing during training. Table~\ref{tab:direction} instead adapts the trained read-only model.}
\label{tab:ablations}
{\scriptsize
\renewcommand{\arraystretch}{0.96}
\setlength{\aboverulesep}{1.2pt}
\setlength{\belowrulesep}{1.2pt}
\setlength{\tabcolsep}{2.5pt}
\begin{adjustbox}{max width=\columnwidth}
\begin{tabular}{@{}lccc@{}}
\toprule
Ablation Variant & Tokens & Box AP & $\Delta$ \\
\midrule
\rowcolor{oursfill}
\textbf{PrefillViT ($\alpha^{(0)} = 1.0$, Block~12)} & 2,860 & \textbf{57.38} & -- \\
\multicolumn{4}{@{}l@{}}{\emph{Training relaxation (Sec.~\ref{sec:pass2})}} \\
Dual-pool concatenation (unit mass) & 2,799 & 55.55 & $-1.83$ \\
Clamped coarse mass $\max(1 - \alpha_{i}, \varepsilon)$ & 2,840 & 57.20 & $-0.18$ \\
Area-conserving ($m \equiv 1$, deploy $+\log 4$) & 2,854 & 57.31 & $-0.07$ \\
Fine-only K/V (end-to-end) & 2,874 & 49.46 & $-7.92$ \\
\multicolumn{4}{@{}l@{}}{\emph{Initialization, cache gradient \& routing}} \\
Sub-unit init (0.95) & 2,868 & 57.25 & $-0.13$ \\
Detached cache & 2,976 & 56.59 & $-0.79$ \\
Intermediate routing (Block~6) & 3,037 & 57.15 & $-0.23$ \\
External MobileNetV3 (2-pass) & 3,354 & 56.70 & $-0.68$ \\
\multicolumn{4}{@{}l@{}}{\emph{Deployment and adaptation}} \\
Continuous eval (pre-binary) & -- & 57.34 & $-0.04$ \\
Frozen ViT trunk & 2,940 & 57.32 & $-0.06$ \\
\bottomrule
\end{tabular}
\end{adjustbox}}
\end{table}

\textbf{Matching attention mass matters more than its absolute value.}
Four unit-mass training slots represent one unsplit parent at inference. Giving its key a $+\log 4$ bias preserves their combined weight and brings accuracy within $0.07$ Box AP of our weighting. Dropping that bias at deployment costs $1.42$ AP for the same checkpoint (Table~\ref{tab:mass_parity}). By comparison, switching from continuous to binary scores with our mass convention changes AP by just $0.04$ (Table~\ref{tab:ablations}).

\textbf{Which parameters need to adapt?}
Freezing the ViT trunk costs just $0.06$ Box AP on B. The learned coarse embedding can already bring parent values closer to the mean of their children (Appendix~\ref{app:cache_drift}). Detaching cached keys and values costs $0.79$ AP despite a larger partition. Together these controls suggest that the fine pass benefits from shaping the context it reads, even when adapting the entire encoder adds little.

\section{Limitations}\label{sec:limitations}

\textbf{Task scope.}
The person and vehicle models learn different partitions through separate training. The experiment measures how supervision changes allocation. It leaves open whether one model could change its allocation in response to a runtime instruction. The score also has no direct calibration to the marginal loss reduction of an individual patch.

\textbf{Transfer across models.}
The read and write experiments span different backbones, resolutions, and split fractions. Task identity alone cannot explain their differences. The short adaptation schedules leave open how much of the remaining fine-only deficit longer training could recover.

\textbf{Execution cost.}
The first pass and sparse execution carry overhead. On ADE20K at $518^2$, eager inference takes $57.9$ ms versus $40.7$ ms for dense inference. Our timing results cover TITAN RTX and RTX~3090 GPUs. During training, the four virtual slots per parent remain active, so inference savings do not imply a shorter training schedule.

\section{Conclusion}\label{sec:conclusion}

PrefillViT spends the full depth of the ViT on a coarse grid before deciding where to spend spatial resolution. This choice lets the router use the detector's own features to leave distractors coarse. Those features remain useful to fine queries even when updating them adds little accuracy. On EVA-02-B, retaining them saves about $40\%$ of encoder FLOPs over two-pass recomputation. The strongest case for this design is small-object detection, where uniform downsampling can discard the detail needed to find an object.

\clearpage
\section*{Impact Statement}

Selective refinement can lower the cost of processing high-resolution images. It can also make errors harder to diagnose. If the coarse pass misses a small object, the model may never examine it at higher resolution. Before deployment in settings where missed detections carry substantial costs, practitioners should evaluate recall across object sizes and scene conditions and inspect which regions the router leaves coarse. The efficiency gains also apply to surveillance, with associated privacy risks.

\bibliography{references}

@inproceedings{howard2019mobilenetv3,
  title = {Searching for {MobileNetV3}},
  author = {Howard, Andrew and Sandler, Mark and Chu, Grace and Chen, Liang-Chieh and Chen, Bo and Tan, Mingxing and Wang, Weijun and Zhu, Yukun and Pang, Ruoming and Vasudevan, Vijay and Le, Quoc V. and Adam, Hartwig},
  booktitle = {Proceedings of the IEEE/CVF International Conference on Computer Vision},
  pages = {1314--1324},
  year = {2019},
  url = {https://openaccess.thecvf.com/content_ICCV_2019/html/Howard_Searching_for_MobileNetV3_ICCV_2019_paper.html}
}

@article{yin2025dart,
  title = {{DART}: Differentiable Dynamic Adaptive Region Tokenizer for Vision Foundation Models},
  author = {Yin, Shicheng and Yin, Kaixuan and Liu, Yang and Chen, Weixing and Lin, Liang},
  journal = {arXiv preprint arXiv:2506.10390},
  year = {2025},
  doi = {10.48550/arXiv.2506.10390},
  url = {https://arxiv.org/abs/2506.10390v3}
}

@inproceedings{rao2021dynamicvit,
  pages = {13937--13949},
  volume = {34},
  title = {{DynamicViT}: Efficient Vision Transformers with Dynamic Token Sparsification},
  author = {Rao, Yongming and Zhao, Wenliang and Liu, Benlin and Lu, Jiwen and Zhou, Jie and Hsieh, Cho-Jui},
  booktitle = {Advances in Neural Information Processing Systems},
  year = {2021},
  url = {https://arxiv.org/abs/2106.02034}
}

@inproceedings{bolya2023tome,
  title = {Token Merging: Your {ViT} but Faster},
  author = {Bolya, Daniel and Fu, Cheng-Yang and Dai, Xiaoliang and Zhang, Peizhao and Feichtenhofer, Christoph and Hoffman, Judy},
  booktitle = {International Conference on Learning Representations},
  year = {2023},
  url = {https://openreview.net/forum?id=JroZRaRw7Eu}
}

@inproceedings{ronen2023quadformer,
  title = {Vision Transformers with Mixed-Resolution Tokenization},
  author = {Ronen, Tomer and Levy, Omer and Golbert, Avram},
  booktitle = {IEEE/CVF Conference on Computer Vision and Pattern Recognition Workshops},
  pages = {4613--4622},
  year = {2023},
  doi = {10.1109/CVPRW59228.2023.00486},
  url = {https://arxiv.org/abs/2304.00287}
}

@inproceedings{deng2009imagenet,
  title = {{ImageNet}: A Large-Scale Hierarchical Image Database},
  author = {Deng, Jia and Dong, Wei and Socher, Richard and Li, Li-Jia and Li, Kai and Fei-Fei, Li},
  booktitle = {Proceedings of the IEEE Conference on Computer Vision and Pattern Recognition},
  pages = {248--255},
  year = {2009},
  doi = {10.1109/CVPR.2009.5206848}
}

@inproceedings{cordts2016cityscapes,
  title = {The {Cityscapes} Dataset for Semantic Urban Scene Understanding},
  author = {Cordts, Marius and Omran, Mohamed and Ramos, Sebastian and Rehfeld, Timo and Enzweiler, Markus and Benenson, Rodrigo and Franke, Uwe and Roth, Stefan and Schiele, Bernt},
  booktitle = {Proceedings of the IEEE Conference on Computer Vision and Pattern Recognition},
  pages = {3213--3223},
  year = {2016},
  url = {https://openaccess.thecvf.com/content_cvpr_2016/html/Cordts_The_Cityscapes_Dataset_CVPR_2016_paper.html}
}

@inproceedings{lin2014coco,
  title = {Microsoft {COCO}: Common Objects in Context},
  author = {Lin, Tsung-Yi and Maire, Michael and Belongie, Serge and Hays, James and Perona, Pietro and Ramanan, Deva and Doll{\'a}r, Piotr and Zitnick, C. Lawrence},
  booktitle = {European Conference on Computer Vision},
  pages = {740--755},
  year = {2014},
  doi = {10.1007/978-3-319-10602-1_48},
  url = {https://link.springer.com/chapter/10.1007/978-3-319-10602-1_48}
}

@inproceedings{jang2017gumbel,
  title = {Categorical Reparameterization with {Gumbel-Softmax}},
  author = {Jang, Eric and Gu, Shixiang and Poole, Ben},
  booktitle = {International Conference on Learning Representations},
  year = {2017},
  url = {https://arxiv.org/abs/1611.01144}
}

@inproceedings{maddison2017concrete,
  title = {The Concrete Distribution: A Continuous Relaxation of Discrete Random Variables},
  author = {Maddison, Chris J. and Mnih, Andriy and Teh, Yee Whye},
  booktitle = {International Conference on Learning Representations},
  year = {2017},
  url = {https://arxiv.org/abs/1611.00712}
}

@article{bengio2013estimating,
  title = {Estimating or Propagating Gradients Through Stochastic Neurons for Conditional Computation},
  author = {Bengio, Yoshua and L{\'e}onard, Nicholas and Courville, Aaron},
  journal = {arXiv preprint arXiv:1308.3432},
  year = {2013},
  url = {https://arxiv.org/abs/1308.3432}
}

@inproceedings{lee2024dtem,
  pages = {54079--54104},
  volume = {37},
  title = {Learning to Merge Tokens via Decoupled Embedding for Efficient Vision Transformers},
  author = {Lee, Dong Hoon and Hong, Seunghoon},
  booktitle = {Advances in Neural Information Processing Systems},
  year = {2024},
  doi = {10.52202/079017-1713},
  url = {https://arxiv.org/abs/2412.10569}
}

@inproceedings{havtorn2023msvit,
  author = {Havtorn, Jakob Drachmann and Royer, Am{\'e}lie and Blankevoort, Tijmen and Bejnordi, Babak Ehteshami},
  title = {{MSViT}: Dynamic Mixed-Scale Tokenization for Vision Transformers},
  booktitle = {Proceedings of the IEEE/CVF International Conference on Computer Vision Workshops},
  pages = {838--848},
  year = {2023},
  url = {https://openaccess.thecvf.com/content/ICCV2023W/NIVT/html/Havtorn_MSViT_Dynamic_Mixed-Scale_Tokenization_for_Vision_Transformers_ICCVW_2023_paper.html}
}

@inproceedings{yin2019ste,
  title = {Understanding Straight-Through Estimator in Training Activation Quantized Neural Nets},
  author = {Yin, Penghang and Lyu, Jiancheng and Zhang, Shuai and Osher, Stanley and Qi, Yingyong and Xin, Jack},
  booktitle = {International Conference on Learning Representations},
  year = {2019},
  url = {https://arxiv.org/abs/1903.05662}
}

@article{fang2023eva02,
  title = {{EVA-02}: A Visual Representation for Neon Genesis},
  author = {Fang, Yuxin and Sun, Quan and Wang, Xinggang and Huang, Tiejun and Wang, Xinlong and Cao, Yue},
  journal = {arXiv preprint arXiv:2303.11331},
  year = {2023},
  url = {https://arxiv.org/abs/2303.11331}
}

@inproceedings{dosovitskiy2021image,
  title = {An Image Is Worth 16x16 Words: Transformers for Image Recognition at Scale},
  author = {Dosovitskiy, Alexey and Beyer, Lucas and Kolesnikov, Alexander and Weissenborn, Dirk and Zhai, Xiaohua and Unterthiner, Thomas and Dehghani, Mostafa and Minderer, Matthias and Heigold, Georg and Gelly, Sylvain and Uszkoreit, Jakob and Houlsby, Neil},
  booktitle = {International Conference on Learning Representations},
  year = {2021},
  url = {https://openreview.net/forum?id=YicbFdNTTy}
}

@inproceedings{choudhury2026apt,
  title = {Faster Vision Transformers with Adaptive Patches},
  author = {Choudhury, Rohan and Kim, JungEun and Park, Jinhyung and Yang, Eunho and Jeni, L{\'a}szl{\'o} A. and Kitani, Kris M.},
  booktitle = {International Conference on Learning Representations},
  year = {2026},
  url = {https://iclr.cc/virtual/2026/poster/10009361}
}

@inproceedings{aasan2025dhvt,
  pages = {97391--97420},
  title = {Differentiable Hierarchical Visual Tokenization},
  author = {Aasan, Marius and Hjelkrem Tan, Martine and Catalano, Nico and Choi, Changkyu and Ram{\'i}rez Rivera, Ad{\'i}n},
  booktitle = {Advances in Neural Information Processing Systems},
  volume = {38},
  year = {2025},
  doi = {10.52202/085713-2930},
  url = {https://papers.nips.cc/paper_files/paper/2025/hash/7efb80373ab158f5ee06fb8aac6b28a0-Abstract-Conference.html}
}

@inproceedings{yin2022avit,
  title = {{A-ViT}: Adaptive Tokens for Efficient Vision Transformer},
  author = {Yin, Hongxu and Vahdat, Arash and Alvarez, Jose M. and Mallya, Arun and Kautz, Jan and Molchanov, Pavlo},
  booktitle = {Proceedings of the IEEE/CVF Conference on Computer Vision and Pattern Recognition},
  pages = {10799--10808},
  year = {2022},
  url = {https://arxiv.org/abs/2112.07658}
}

@inproceedings{wang2021dvt,
  title = {Not All Images Are Worth 16x16 Words: Dynamic Transformers for Efficient Image Recognition},
  author = {Wang, Yulin and Huang, Rui and Song, Shiji and Huang, Zeyi and Huang, Gao},
  booktitle = {Advances in Neural Information Processing Systems},
  volume = {34},
  pages = {11960--11973},
  year = {2021},
  url = {https://arxiv.org/abs/2105.15075}
}

@inproceedings{he2022mae,
  title={Masked Autoencoders Are Scalable Vision Learners},
  author={He, Kaiming and Chen, Xinlei and Xie, Saining and Li, Yanghao and Doll{\'a}r, Piotr and Girshick, Ross},
  booktitle={Proceedings of the IEEE/CVF Conference on Computer Vision and Pattern Recognition (CVPR)},
  year={2022}
}

@inproceedings{eomt,
  title={Your {ViT} is Secretly an Image Segmentation Model},
  author={Kerssies, Tommie and Cavagnero, Niccol{\`o} and Hermans, Alexander and Norouzi, Narges and Averta, Giuseppe and Leibe, Bastian and Dubbelman, Gijs and de Geus, Daan},
  booktitle={Proceedings of the IEEE/CVF Conference on Computer Vision and Pattern Recognition (CVPR)},
  pages={25303--25313},
  year={2025},
  doi={10.1109/CVPR52734.2025.02356}
}

@article{gong2025cubistmerge,
  title = {{CubistMerge}: Spatial-Preserving Token Merging for Diverse {ViT} Backbones},
  author = {Gong, Wenyi and Lis, Mieszko},
  journal = {arXiv preprint arXiv:2509.21764},
  year = {2025},
  doi = {10.48550/arXiv.2509.21764},
  url = {https://arxiv.org/abs/2509.21764}
}

@inproceedings{norouzi2024algm,
  title = {{ALGM}: Adaptive Local-then-Global Token Merging for Efficient Semantic Segmentation with Plain Vision Transformers},
  author = {Norouzi, Narges and Orlova, Svetlana and de Geus, Daan and Dubbelman, Gijs},
  booktitle = {Proceedings of the IEEE/CVF Conference on Computer Vision and Pattern Recognition},
  pages = {15773--15782},
  year = {2024},
  doi = {10.1109/CVPR52733.2024.01493},
  url = {https://openaccess.thecvf.com/content/CVPR2024/html/Norouzi_ALGM_Adaptive_Local-then-Global_Token_Merging_for_Efficient_Semantic_Segmentation_with_CVPR_2024_paper.html}
}

@inproceedings{li2023ailurus,
  title = {{AiluRus}: A Scalable {ViT} Framework for Dense Prediction},
  author = {Li, Jin and Wang, Yaoming and Zhang, Xiaopeng and Shi, Bowen and Jiang, Dongsheng and Li, Chenglin and Dai, Wenrui and Xiong, Hongkai and Tian, Qi},
  booktitle = {Advances in Neural Information Processing Systems},
  volume = {36},
  pages = {30979--30996},
  year = {2023},
  url = {https://papers.nips.cc/paper_files/paper/2023/hash/62c9aa4d48329a85d1e36d5b6d0a6a32-Abstract-Conference.html}
}

@inproceedings{chen2023cfvit,
  title = {{CF-ViT}: A General Coarse-to-Fine Method for Vision Transformer},
  author = {Chen, Mengzhao and Lin, Mingbao and Li, Ke and Shen, Yunhang and Wu, Yongjian and Chao, Fei and Ji, Rongrong},
  booktitle = {Proceedings of the AAAI Conference on Artificial Intelligence},
  volume = {37},
  number = {6},
  pages = {7042--7052},
  year = {2023},
  url = {https://arxiv.org/abs/2203.03821}
}

@inproceedings{dao2024flash2,
  title = {{FlashAttention-2}: Faster Attention with Better Parallelism and Work Partitioning},
  author = {Dao, Tri},
  booktitle = {International Conference on Learning Representations},
  year = {2024},
  url = {https://arxiv.org/abs/2307.08691}
}

@article{dvsp2026,
  title = {Differentiable Virtual-Slot Partitioning for Adaptive Tokenization in Vision Transformers},
  author = {He, Gaoxiang and Zhu, Bin and Xie, Bo and Yu, Xiaotong and Chen, Yi and Yan, Hongfei},
  journal = {arXiv preprint arXiv:2611.11058},
  year = {2026},
  doi = {10.48550/arXiv.2611.11058},
  url = {https://arxiv.org/abs/2611.11058}
}

@inproceedings{li2022vitdet,
  title = {Exploring Plain Vision Transformer Backbones for Object Detection},
  author = {Li, Yanghao and Mao, Hanzi and Girshick, Ross and He, Kaiming},
  booktitle = {European Conference on Computer Vision},
  pages = {280--296},
  year = {2022},
  url = {https://arxiv.org/abs/2203.16527}
}

@article{su2021roformer,
  title = {{RoFormer}: Enhanced Transformer with Rotary Position Embedding},
  author = {Su, Jianlin and Lu, Yu and Pan, Shengfeng and Murtadha, Ahmed and Wen, Bo and Liu, Yunfeng},
  journal = {arXiv preprint arXiv:2104.09864},
  year = {2021},
  doi = {10.48550/arXiv.2104.09864},
  url = {https://arxiv.org/abs/2104.09864}
}

@inproceedings{zhou2017ade20k,
  title = {Scene Parsing through {ADE20K} Dataset},
  author = {Zhou, Bolei and Zhao, Hang and Puig, Xavier and Fidler, Sanja and Barriuso, Adela and Torralba, Antonio},
  booktitle = {Proceedings of the IEEE Conference on Computer Vision and Pattern Recognition},
  pages = {5122--5130},
  year = {2017},
  url = {https://openaccess.thecvf.com/content_cvpr_2017/html/Zhou_Scene_Parsing_Through_CVPR_2017_paper.html}
}

@inproceedings{tang2022quadtree,
  title = {Quadtree Attention for Vision Transformers},
  author = {Tang, Shitao and Zhang, Jiahui and Zhu, Siyu and Tan, Ping},
  booktitle = {International Conference on Learning Representations},
  year = {2022},
  url = {https://openreview.net/forum?id=fR-EnKWL_Zb}
}

@inproceedings{chen2023autofocusformer,
  title = {{AutoFocusFormer}: Image Segmentation off the Grid},
  author = {Chen, Ziwen and Patnaik, Kaushik and Zhai, Shuangfei and Wan, Alvin and Ren, Zhile and Schwing, Alexander and Colburn, Alex and Li, Fuxin},
  booktitle = {Proceedings of the IEEE/CVF Conference on Computer Vision and Pattern Recognition},
  pages = {18227--18236},
  year = {2023},
  doi = {10.1109/CVPR52729.2023.01748}
}

@inproceedings{hatamizadeh2024fastervit,
  title = {{FasterViT}: Fast Vision Transformers with Hierarchical Attention},
  author = {Hatamizadeh, Ali and Heinrich, Greg and Yin, Hongxu and Tao, Andrew and Alvarez, Jose M. and Kautz, Jan and Molchanov, Pavlo},
  booktitle = {International Conference on Learning Representations},
  year = {2024},
  url = {https://openreview.net/forum?id=kB4yBiNmXX}
}

@inproceedings{pope2023efficiently,
  title = {Efficiently Scaling Transformer Inference},
  author = {Pope, Reiner and Douglas, Sholto and Chowdhery, Aakanksha and Devlin, Jacob and Bradbury, James and Heek, Jonathan and Xiao, Kefan and Agrawal, Shivani and Dean, Jeff},
  booktitle = {Proceedings of Machine Learning and Systems},
  volume = {5},
  year = {2023},
  url = {https://proceedings.mlsys.org/paper_files/paper/2023/hash/c4be71ab8d24cdfb45e3d06dbfca2780-Abstract-mlsys2023.html}
}

@inproceedings{liu2021swin,
  title = {{Swin} Transformer: Hierarchical Vision Transformer using Shifted Windows},
  author = {Liu, Ze and Lin, Yutong and Cao, Yue and Hu, Han and Wei, Yixuan and Zhang, Zheng and Lin, Stephen and Guo, Baining},
  booktitle = {Proceedings of the IEEE/CVF International Conference on Computer Vision},
  pages = {9992--10002},
  year = {2021},
  doi = {10.1109/ICCV48922.2021.00986}
}

@inproceedings{wang2021pvt,
  title = {Pyramid Vision Transformer: A Versatile Backbone for Dense Prediction without Convolutions},
  author = {Wang, Wenhai and Xie, Enze and Li, Xiang and Fan, Deng-Ping and Song, Kaitao and Liang, Ding and Lu, Tong and Luo, Ping and Shao, Ling},
  booktitle = {Proceedings of the IEEE/CVF International Conference on Computer Vision},
  pages = {548--558},
  year = {2021},
  doi = {10.1109/ICCV48922.2021.00061}
}

@inproceedings{yang2022querydet,
  title = {{QueryDet}: Cascaded Sparse Query for Accelerating High-Resolution Small Object Detection},
  author = {Yang, Chenhongyi and Huang, Zehao and Wang, Naiyan},
  booktitle = {Proceedings of the IEEE/CVF Conference on Computer Vision and Pattern Recognition},
  pages = {13668--13677},
  year = {2022},
  url = {https://arxiv.org/abs/2103.09136}
}

@article{kimhi2025waveclip,
  title = {{WAVECLIP}: Wavelet Tokenization for Adaptive-Resolution {CLIP}},
  author = {Kimhi, Moshe and Koifman, Erez and Rivlin, Ehud and Schwartz, Eli and Baskin, Chaim},
  journal = {arXiv preprint arXiv:2509.21153},
  year = {2025},
  url = {https://arxiv.org/abs/2509.21153}
}
\bibliographystyle{icml2027}

\newpage
\appendix
\setcounter{figure}{0}
\setcounter{table}{0}
\setcounter{equation}{0}
\renewcommand{\thefigure}{S\arabic{figure}}
\renewcommand{\thetable}{S\arabic{table}}
\renewcommand{\theequation}{S\arabic{equation}}
\renewcommand{\theHfigure}{S\arabic{figure}}
\renewcommand{\theHtable}{S\arabic{table}}
\renewcommand{\theHequation}{S\arabic{equation}}

\section{From Token Counts to Compute}\label{app:complexity}

\textbf{A worked example.}
Consider a $96\times96$ fine grid with $R=2{,}304$ parents. Splitting 184 parents ($\rho\approx0.08$) leaves 2,120 coarse sites and creates 736 fine sites. Thus the output partition contains 2,856 visual tokens for every adaptive method in Table~\ref{tab:app_operating}. PrefillViT performs 3,040 token updates per layer because the first pass has already processed all 184 parents that will be split.

\begin{table}[t]
\centering
\caption{\textbf{One global layer at $1536^2$ with 184 splits.} Token updates and attention pairs are shown relative to the dense grid. The CNN cost is separate.}
\label{tab:app_operating}
{\scriptsize
\setlength{\tabcolsep}{2.2pt}
\begin{adjustbox}{max width=\columnwidth}
\begin{tabular}{@{}lccc@{}}
\toprule
\textbf{Method} & \textbf{Pass 1 + 2 / Layer} & \textbf{Total (\%)} & \textbf{Attn Pairs (\%)} \\
\midrule
Dense EVA-02-B ($4R$) & 9,216 & 9,216 (100\%) & $84.9\text{M}$ (100\%) \\
CF-ViT-style recompute & 2,304 + 2,856 & 5,160 (56.0\%) & $13.5\text{M}$ (15.9\%) \\
DVSP~\citep{dvsp2026} & 2,856 (+ CNN) & 2,856 (31.0\%) & $8.16\text{M}$ (9.6\%) \\
\rowcolor{oursfill}
\textbf{PrefillViT (Ours)} & \textbf{2,304 + 736} & \textbf{3,040 (33.0\%)} & \textbf{$7.41\text{M}$ (8.7\%)} \\
\bottomrule
\end{tabular}
\end{adjustbox}}
\end{table}

\textbf{Attention pairs.}
The coarse pass forms $R^2$ pairs. Fine queries in Pass~2 form $736\times2{,}856$ pairs. Recomputing the mixed grid would add $2{,}120\times2{,}856$ pairs and 2,120 feed-forward updates. Single-pass DVSP forms $2{,}856^2$ pairs. At this split fraction, PrefillViT saves approximately 0.75 million pairs relative to DVSP while processing 184 more tokens.

\textbf{Including projections and feed-forward layers.}
For hidden dimension $d$, we count $4d^2$ multiply-adds for the attention projections and $8d^2$ for the feed-forward layer per token. The latter corresponds to a width-$4d$ MLP or a gated MLP of width $8d/3$. Each attention pair costs $2d$ multiply-adds for scoring and value aggregation. Multiplying the differences in token updates and pairs by these costs gives Eq.~\eqref{eq:crossover}. For $R=2{,}304$ and $d=768$, the crossover $2/3-2d/R$ is zero. The reduction in pairs alone therefore cannot establish a FLOP advantage over DVSP-B at equal split fractions.

\textbf{Local attention.}
Let $W$ equal windows each contain $R/W$ parents with local split fractions $\rho_w$. Summing the local pair differences gives
\begin{equation}
 \Delta_{\rm pairs}^{\rm local}=\frac{R^2}{W}
 \left[3\rho^2-2\rho+3\,\mathrm{Var}_w(\rho_w)\right].
\end{equation}
Here $\rho$ is the mean of $\rho_w$. Concentrating splits in a few windows reduces the advantage in pair counts compared with spreading them uniformly. This is why we report measured encoder costs for the hybrid EVA-02 backbone.

\textbf{Extension to further scales.}
A three-level hierarchy with patch widths 64, 32, and 16 would begin with $R/4$ regions and process at most $R/4+R+4R$ spatial tokens per layer across all passes. Extending the cache to this setting would require choosing which intermediate states to retain and training decisions at both split levels. Our experiments use two levels.

\section{Where Do the Selected Patches Fall?}\label{app:qualitative}

\begin{figure*}[t]
\centering
\includegraphics[width=\textwidth]{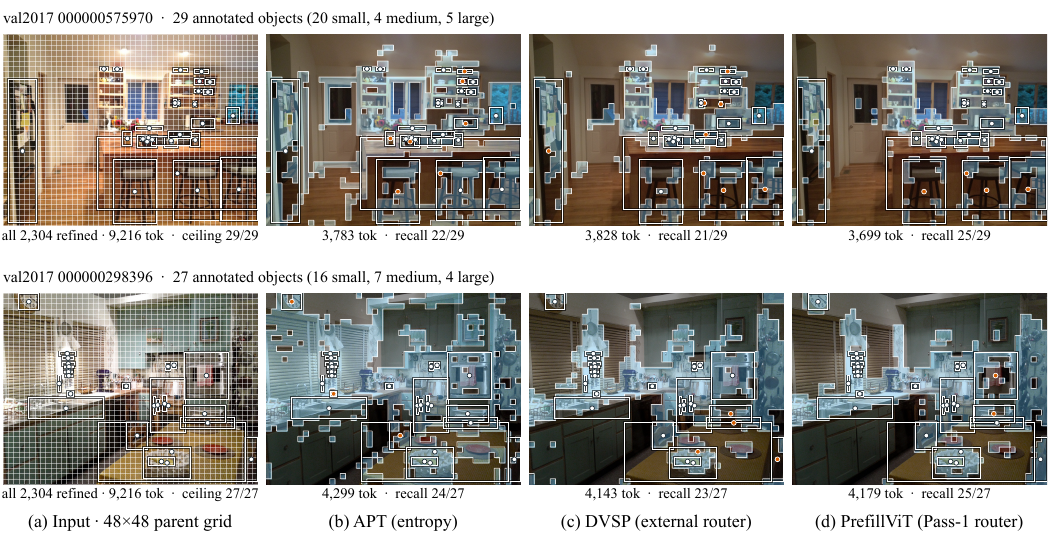}
\caption{\textbf{Routing on two crowded COCO scenes.} Tinted regions receive fine patches. White dots mark annotated box centers inside those regions and red dots mark centers outside. Each panel gives the realized token count and center coverage.}
\label{fig:qualitative}
\end{figure*}

We compare three tokenizers on crowded COCO images. Among 24 audited scenes, Figure~\ref{fig:qualitative} shows the two with the closest token counts across methods. The maximum count exceeds the minimum by $3.5\%$ and $3.8\%$, respectively. The images contain more objects than usual and use 3,699--4,299 tokens per method. We keep the dataset-level APT calibration and the fixed binary rule for learned routers.

Similar token budgets can leave different objects without fine features. For each non-crowd box we check whether the parent at its center is refined, requiring all four children for APT. PrefillViT misses four centers in the first scene and two in the second, compared with eight and four for DVSP and seven and three for APT. A missed center can still have useful features nearby. These examples illustrate where the methods allocate tokens and cannot establish a difference in detection recall.

\section{Cross-Scale Interaction Across Tasks}\label{app:cross_task}

Table~\ref{tab:same_weights_bidir} separates the effects of reading coarse context and updating it. Positive entries mean that enabling the indicated interaction improves the metric. We keep all unrefined output sites in the fine-only comparison. For MAE, the classifier still pools those coarse features. A change in the reported score thus comes from how the fine features are computed.

\textbf{Classification.}
On ImageNet the classifier pools coarse and fine features together, so it can still combine the two scales when fine queries cannot read coarse keys. With the original MAE-B/L weights, read-only refinement gains $7.46/6.14$ Top-1 points over a coarse grid. Disabling reads removes only $0.77/0.23$ points of that gain (Figure~\ref{fig:direction}b). Most of the improvement therefore survives with fine patches attending only to one another. Adaptation leaves the contribution of reads small ($0.57/0.30$ points). We use the same learned partitions throughout, with mean split fractions of $29.2/23.9\%$. Dense Top-1 before and after adaptation is $83.59/83.56$ on B and $85.87/85.82$ on L.

\begin{table}[t]
\centering
\caption{\textbf{Write-back on ImageNet-1k and ADE20K.} Matched pairs use separately trained models at similar token counts. The budget is the token count or relative encoder FLOPs. We compute differences before rounding.}
\label{tab:cross_task}
{\scriptsize
\setlength{\tabcolsep}{2.2pt}
\begin{adjustbox}{max width=\columnwidth}
\begin{tabular}{@{}lcccc@{}}
\toprule
Task / Model & Budget & Read-only & Bidir. & $\Delta_{\mathrm{wb}}$ \\
\midrule
\multicolumn{5}{@{}l@{}}{\emph{ImageNet-1k classification (MAE-B/L, 50k Top-1 \%)}} \\
MAE-B (trained) & 91.9 tok & 82.04 & 82.29 & $+0.25$ \\
MAE-B (standard) & 91.9 tok & 81.95 & 82.26 & $+0.31$ \\
MAE-L (trained) & 84.1 tok & 84.76 & 85.08 & $+0.32$ \\
MAE-L (standard) & 84.1 tok & 84.68 & 85.16 & $+0.48$ \\
\midrule
\multicolumn{5}{@{}l@{}}{\emph{ADE20K segmentation (EoMT-L, $518^{2}$, mIoU)}} \\
\rowcolor{oursfill}
Same weights ($\lambda = 3.5$) & 71.7\% & \textbf{58.68} & 58.99 & $+0.32$ \\
\rowcolor{oursfill}
Same weights (Bidir.\ $\lambda = 4.0$) & 83.4\% & \textbf{58.80} & 59.12 & $+0.32$ \\
\rowcolor{oursfill}
Matched ($\lambda = 3.5$) & 71.7\% / 83.4\% & \textbf{58.68} & 59.12 & $+0.44$ \\
\rowcolor{oursfill}
Matched ($4.5/5.5$) & 65.8\% / 79.5\% & \textbf{58.67} & 59.25 & $+0.58$ \\
\rowcolor{oursfill}
3-seed ($\lambda = 3.5/4.0$) & 657 / 659 & \textbf{58.62}\textsuperscript{$\pm 0.05$} & 58.99\textsuperscript{$\pm 0.12$} & $+0.37$ \\
\bottomrule
\end{tabular}
\end{adjustbox}}
\end{table}

\textbf{Changing only the readout.}
To test whether the final pooling rule changes sensitivity to write-back, we fit three ridge regression heads on the same MAE-B partition using a seeded subset of ImageNet-1k. Average pooling gives $37\%$ of its mass to unrefined sites. The class token can attend to these sites, while fine-only pooling excludes them from the final average. For this experiment, fine-only \emph{pooling} changes the readout, whereas fine-only \emph{attention} in Table~\ref{tab:same_weights_bidir} removes cached keys and values.

\begin{table}[t]
\centering
\caption{\textbf{Fixed-partition readout comparison on MAE-B.} All heads use 30,000 training images and the same 50,000 validation images. Intervals are paired 95\% confidence intervals for the change in Top-1 accuracy.}
\label{tab:app_readout}
{\scriptsize
\setlength{\tabcolsep}{2.2pt}
\begin{adjustbox}{max width=\columnwidth}
\begin{tabular}{@{}lcccc@{}}
\toprule
Readout & Read-only & Bidir. & $\Delta_{\mathrm{wb}}$ & 95\% CI \\
\midrule
\multicolumn{5}{@{}l@{}}{\emph{Original MAE-B weights}} \\
\texttt{[CLS]} readout & 74.39 & 74.87 & $+0.48$ pp & \texttt{[+0.33, +0.63]} \\
\texttt{avg-pool} (native) & 78.44 & 79.01 & $+0.57$ pp & \texttt{[+0.43, +0.71]} \\
Fine-only pooling & 61.85 & 61.97 & $+0.11$ pp & \texttt{[-0.03, +0.26]} \\
\midrule
\multicolumn{5}{@{}l@{}}{\emph{Adapted MAE-B weights}} \\
\texttt{[CLS]} readout & 75.06 & 75.38 & $+0.32$ pp & \texttt{[+0.17, +0.47]} \\
\texttt{avg-pool} (native) & 79.21 & 79.61 & $+0.40$ pp & \texttt{[+0.26, +0.55]} \\
Fine-only pooling & 63.55 & 63.24 & $-0.30$ pp & \texttt{[-0.45, -0.16]} \\
\bottomrule
\end{tabular}
\end{adjustbox}}
\end{table}

The benefit of write-back depends on whether the classifier can use the updated sites. Average pooling and the class token benefit under both sets of weights (Table~\ref{tab:app_readout}). With fine-only pooling, the interval includes zero on the original trunk and favors read-only inference after adaptation. Fine-only pooling also sacrifices substantial accuracy. Its low sensitivity to write-back comes with the loss of useful coarse information.

\textbf{ADE20K.}
Updating coarse sites may matter most when the prediction spans a large region. On 2,000 ADE20K images, write-back helps stuff classes more than things ($0.39$--$0.43$ versus $0.27$--$0.28$ mIoU), with an overall gain of $0.32$ under either set of weights. Separate training preserves this ordering across three seeds ($0.51$ for stuff, $0.29$ for things, $0.37$ overall). Class type is only a proxy for spatial extent. At the lower budget, PrefillViT ($\lambda=5.65$) reaches $58.50\pm0.02$ mIoU at $60.9\pm0.7\%$ relative FLOPs, compared with $58.04\pm0.04$ for DVSP ($\lambda=8$).

For the dense downsampling comparison, two-seed means at $384^2$ and $416^2$ are $58.09$ and $58.66$ mIoU at $52.73\%$ and $62.81\%$ of encoder FLOPs. Linear interpolation to $60.2\%$ gives $58.51$. The single-run $58.52$ in Table~\ref{tab:ade20k} differs by less than the seed spread at either dense resolution. The full-resolution entry in that table is the released checkpoint, while the downsampled models receive an epoch of adaptation.

\begin{table}[t]
\centering
\caption{\textbf{Cityscapes on EoMT-L.} The upper panel compares adapted models on 500 validation images, with an unadapted dense reference. Latencies are median milliseconds over 64 inputs. The lower panel holds weights and partitions fixed and changes only the second pass.}
\label{tab:app_cityscapes}
{\scriptsize
\setlength{\tabcolsep}{1.8pt}
\begin{adjustbox}{max width=\columnwidth}
\begin{tabular}{@{}lcccc@{}}
\toprule
Model & rFLOPs & 3090 / TITAN & mIoU & Speedup / Note \\
\midrule
\multicolumn{5}{@{}l@{}}{\emph{Same-resolution $1024^{2}$ \& true-downsampling dense controls (4-ep head adapt)}} \\
Dense-L $1024^{2}$ (eval) & 100.0\% & 139.0 / -- & 84.38 & Released checkpoint \\
Dense-L $1024^{2}$ (adapt) & 100.0\% & 139.0 / 172.7 & 84.67 & 4-ep dense ctrl \\
Dense-L $768^{2}$ (down) & 46.4\% & -- / 90.9 & 83.59 & $1.90\times$ TITAN, lower mIoU \\
Dense-L $736^{2}$ (down) & 41.7\% & -- / -- & 83.34 & Direct FLOPs match ($-1.09$) \\
Dense-L $704^{2}$ (down) & 37.3\% & -- / 75.6 & 83.07 & $2.28\times$ TITAN, lower mIoU \\
Dense-L $640^{2}$ (down) & 29.5\% & -- / 63.6 & 82.55 & $2.72\times$ TITAN, lower mIoU \\
DVSP-L ($\lambda = 5.0$) & 37.3\% & 92.4 / -- & 83.76 & $1.50\times$ vs.\ $1024^{2}$ \\
Bidir.\ ctrl-L ($\lambda = 2.5$) & 53.4\% & 106.5 / -- & 84.24 & $1.31\times$ vs.\ $1024^{2}$ \\
\rowcolor{oursfill}
\textbf{PrefillViT-L ($\lambda = 2.0$)} & \textbf{41.1\%} & \textbf{100.6 / 114.6} & \textbf{84.43} & \textbf{1.38$\times$ / 1.51$\times$} \\
\midrule
\multicolumn{5}{@{}l@{}}{\emph{Same-weights Pass-2 switch on $1024^{2}$ (unidir.\ $\rightarrow$ bidir., 500 val)}} \\
PrefillViT-L ($\lambda = 2.0$) & -- & -- & $84.43 \rightarrow 84.24$ & $\Delta_{\mathrm{wb}} = -0.19$ (\texttt{30\%}) \\
Bidir.\ ctrl-L ($\lambda = 2.5$) & -- & -- & $84.49 \rightarrow 84.24$ & $\Delta_{\mathrm{wb}} = -0.25$ (\texttt{28\%}) \\
\bottomrule
\end{tabular}
\end{adjustbox}}
\end{table}

\textbf{Cityscapes.}
A dense pixel-level readout alone cannot explain the ADE20K gain. On Cityscapes, full recomputation slightly lowers mIoU on both checkpoints (Table~\ref{tab:app_cityscapes}). Preserving input resolution appears more useful here. PrefillViT averages $84.45$ mIoU, exceeding the closest dense FLOP match at $736^2$ by $1.12$. Two-seed means at $704^2$, $736^2$, and $768^2$ are $83.07$, $83.33$, and $83.61$, with seed ranges at most $0.03$ across these comparisons. We adapt the head for four epochs with a frozen trunk, match training and validation short sides for each dense resolution, and score at native label resolution. The table reports the first seed. We timed $768^2$ on TITAN in a later idle session.

\section{How Changes in Cached States Reach the Output}\label{app:cache_drift}

\textbf{Measuring representation change.}
For a fixed partition, compare the coarse state retained from Pass~1 with the corresponding state after bidirectional recomputation. We track relative $L_2$ differences from the encoder to the prediction head (Table~\ref{tab:drift_anatomy}). In this analysis, foreground and background refer to the model's refinement decisions. Either set may include annotated objects.

\begin{table}[t]
\centering
\caption{\textbf{Feature changes under read-only execution.} We compare 64 COCO images, 256 ImageNet images, and 64 ADE20K images. BG and FG denote unrefined and refined sites. The last column measures different stages for each architecture. SVD top-4 is the share of drift energy in the leading four singular directions.}
\label{tab:drift_anatomy}
{\scriptsize
\setlength{\tabcolsep}{2.0pt}
\begin{adjustbox}{max width=\columnwidth}
\begin{tabular}{@{}lcccc@{}}
\toprule
Model / Checkpoint & Raw BG rel $L_{2}$ & SVD top-4 & Eff.\ rank & Downstream rel $L_{2}$ \\
\midrule
\rowcolor{oursfill}
EVA-02-B (PrefillViT, $\lambda = 0.30$) & 0.153 & 31.0\% & 87.8 & 0.078 / 0.042 (\texttt{SFP p3}) \\
EVA-02-B (Frozen ViT trunk) & 0.174 & 30.2\% & 93.1 & 0.090 / 0.042 (\texttt{SFP p3}) \\
MAE-B (ImageNet-1k trained) & 0.285 & 63.2\% & 13.5 & 0.172 (logit) \\
MAE-L (ImageNet-1k trained) & 0.225 & 74.7\% & 9.0 & 0.170 (logit) \\
EoMT-L (ADE20K, $\lambda = 3.5$) & 0.341 & 51.6\% & 26.0 & 0.159 / 0.091 (logit BG/FG) \\
\bottomrule
\end{tabular}
\end{adjustbox}}
\end{table}

\textbf{Attention mass depends on the number of keys.}
At a typical COCO split fraction of $0.08$, unrefined sites contribute about $74\%$ of the keys seen by fine queries. A large share of attention on those sites is therefore expected even if every key receives equal weight. After normalizing the attention share by the corresponding key fraction, the measured lift is at most $0.92$ across 56 global-layer comparisons on EVA-02-B/L. Aggregate attention mass alone does not explain why coarse reads help.

\textbf{Following the detection head.}
Changes in coarse features need not shrink at every stage for the final prediction to remain stable. On EVA-02-B the pyramid reduces relative differences on unrefined sites from $15.3\%$ to $7.8$--$8.1\%$ at P2 and P3, but P4 and P5 retain $9.8$--$10.8\%$. RoIAlign increases the difference from $6.6\%$ to $8.2\%$. The box head and its 81-class projection then reduce it to a mean of $2.4\%$ at the logits (median $1.95\%$).

\textbf{Testing for privileged directions.}
We compare each observed change with 1,000 norm-matched changes from other examples, keeping the input and classifier weights fixed. The observed change in classifier output lies at quantile $0.985$ for EoMT-L background masks, $1.000$ for its query classifier, and $0.283$ for MAE-B average pooling. These results provide little support for the hypothesis that the changes align systematically with directions that the classifier ignores. In a separate EoMT-L probe of the complete head, the final background score has median relative change $0.035$ and mean $0.144$. A small fraction of large changes raises the mean.

\textbf{Alignment with a frozen trunk.}
A router could improve apparent alignment by selecting regions where parent and child features already agree. We remove this explanation by imposing the same image-gradient partition ($\rho=0.08$) on five EVA-02-B checkpoints over 32 COCO images. The cosine similarity between a cached parent value and the mean of its four child values rises from $0.7034$ to $0.7328$ with the trunk frozen and $0.7384$ with full adaptation. The learned coarse embedding thus recovers $84\%$ of the alignment gain on a fixed partition, close to the $88\%$ with each model's own router. This helps explain why freezing the trunk remains competitive ($57.32$ versus $57.38$ Box AP on B and $60.79$ versus $60.36$ on L).

\section{Experimental Details and Reproducibility}\label{app:repro}

\begin{table}[t]
\centering
\caption{\textbf{Default adaptation schedules.} Grid sizes refer to fine and coarse patches. The specialized COCO runs use the separate schedule in Appendix~\ref{app:selectivity}.}
\label{tab:repro}
{\scriptsize
\setlength{\tabcolsep}{2.0pt}
\begin{adjustbox}{max width=\columnwidth}
\begin{tabular}{@{}lcccc@{}}
\toprule
Setting & COCO (\texttt{EVA-02-B/L}) & ADE20K (\texttt{EoMT-L}) & Cityscapes (\texttt{EoMT-L}) & ImageNet (\texttt{MAE-B/L}) \\
\midrule
Input / grids & $1536^{2}$ ($96^{2}$ / $48^{2}$) & $518^{2}$ ($32^{2}$ / $16^{2}$) & $1024^{2}$ ($64^{2}$ / $32^{2}$) & $224^{2}$ ($14^{2}$ / $7^{2}$) \\
Effective batch & 128 or 120 & 16 & 8 & 120 \\
Schedule & 1 epoch, step & 1 epoch, flat-cos & 4 epochs, flat-cos & 1 epoch, cosine \\
Precision / trunk & FP16 / trainable & FP16 / frozen trunk & FP16 / frozen trunk & BF16 / frozen body \\
Task / router LR & \texttt{5e-6} / \texttt{1e-3} & \texttt{1e-4} / \texttt{1e-4} & \texttt{1e-4} / \texttt{1e-4} & \texttt{1e-6} / \texttt{1e-3} \\
Weight decay & \texttt{0.1} & \texttt{0.05} & \texttt{0.05} & \texttt{0.05} \\
Penalty ($\lambda$) & \texttt{0.30, 0.20, 0.15, 0.10} & \texttt{5.65, 4.5, 3.5} & \texttt{2.0} & \texttt{0.30} \\
\bottomrule
\end{tabular}
\end{adjustbox}}
\end{table}

\textbf{Training schedules.}
Table~\ref{tab:repro} reports the default settings. For COCO, EVA-02-B at $\lambda=0.30$ and $0.20$ uses the original batch of 128 for 925 updates. EVA-02-L and the B runs at $\lambda=0.10$ use 120 for 986 updates. Router weight decay is $0.05$. The dense resolution controls use one epoch at batch 128. The additional B model at $\lambda=0.15$ reaches $57.52$ Box AP, $40.84$ $\mathrm{AP}_S$, and $48.78$ Mask AP with 3,106 tokens, $25.2\%$ encoder FLOPs, and $74.2$ ms detector latency. ADE20K, Cityscapes, and ImageNet-1k use 1,264, 1,488, and 10,677 updates, respectively. Cityscapes uses $\lambda=2.5$ for the bidirectional control and $5.0$ for DVSP. The main one-epoch runs use a constant sparsity penalty.

\textbf{COCO replication and recovery.}
Across seeds 20261009--20261011, read-only and fully recomputed models reach $57.34\pm0.04$ and $57.47\pm0.07$ Box AP (mean and standard deviation). A three-epoch run with 2,773 updates and learning-rate drops at 2,400 and 2,700 reaches $57.35$ and $57.57$. For the fine-only recovery experiment in Table~\ref{tab:direction}, we initialize from the read-only model, remove coarse keys and values in the packed second pass, and train for 925 updates at $5\times10^{-6}$. Freezing the router head still allows its input features to change. The mean partition grows from 2,860 to 2,887 tokens, so recovery can include changes in allocation. The end-to-end ablation in Table~\ref{tab:ablations} instead learns the router and backbone together without cache blending and removes coarse keys at inference.

\textbf{Adapting CF-ViT.}
On EVA-02, which lacks a class token, the CF-ViT control~\citep{chen2023cfvit} ranks patches by attention received, averaged across heads in global layers. The first stage halves each spatial dimension by bilinear interpolation. We supervise the second-stage grid and enable selection at the start of training. The selected fractions are $0.0804$ for B and $0.0704$ for L. The ADE20K comparisons use $0.2031$ and $0.5195$. The bidirectional two-pass control instead shares our learned router design and recomputes the full mixed sequence.

\begin{table}[t]
\centering
\caption{\textbf{Matching the mass of an unsplit parent.} COCO Box AP for EVA-02-B at $1536^2$. The two training conventions yield 2,860 and 2,854 visual tokens. Changes are relative to the top-left entry.}
\label{tab:mass_parity}
{\scriptsize
\renewcommand{\arraystretch}{0.88}
\setlength{\tabcolsep}{4.0pt}
\begin{adjustbox}{max width=\columnwidth}
\begin{tabular}{@{}lcc@{}}
\toprule
\textbf{Training convention} & \textbf{Deploy $1\times$ (no bias)} & \textbf{Deploy $4\times$ ($+\log 4$)} \\
\midrule
Proposed $m(\alpha)$ & \cellcolor{oursfill}\textbf{57.38} (ref) & 56.86 ($-0.52$) \\
Area $m \equiv 1$ (mass 4) & 55.89 ($-1.49$) & \cellcolor{oursfill}\textbf{57.31} ($-0.07$) \\
\bottomrule
\end{tabular}
\end{adjustbox}}
\end{table}

\textbf{Attention mass and score range.}
With four unit-mass slots, the deployed coarse key needs a logit offset of $\log 4$. Equation~\eqref{eq:slot_attn} makes this offset zero. Table~\ref{tab:mass_parity} tests all four combinations. Appending a unit-mass parent key leaves it active even when all children are active. Clamping its mass at $\max(1-\alpha_i,\varepsilon)$ avoids most of this duplication but yields zero mass gradient at dense initialization. Blending preserves the gradient (Sec.~\ref{sec:pass2}). On 147,456 parents from 64 COCO validation images, $84.1\%$ of scores fall in $[-0.1,0.1]$, $4.9\%$ are at least $0.9$, and $1.4\%$ lie in $[0.4,0.6]$. Scores above one account for $0.40\%$. In the final training interval the fraction at or below the floor ($\alpha\leq-1/3$) is $0.00\%$ for COCO-B and Cityscapes. On ADE20K it is $0.49\%$ at $\lambda=5.65$ and $2.00\%$ at $\lambda=3.5$.

\textbf{Scene-level analysis.}
For Figure~\ref{fig:direction}a we evaluate each image separately with COCOeval at IoU thresholds $0.50,0.55,\ldots,0.95$ and at most 100 detections. We average over categories with non-crowd ground truth and bootstrap the mean paired difference within each bin. This per-image metric weights scenes equally, unlike dataset AP. The foreground fraction uses annotated area. Adjacent background counts background pixels within one patch of a ground-truth boundary. The small-object share uses annotated instances of area at most $32^2$ pixels on the network canvas. At IoU $0.5$ the two paths yield equal true-positive counts on $90.4\%$ of scored images. Counts can agree even when the boxes or confidence scores differ.

\textbf{Measuring computation.}
We count both passes, the router, embedding, and reconstruction on COCO. Segmentation counts use the query, key, and output lengths of each transformer block and omit prefix and task tokens. On ADE20K, direct FLOP counting gives $63.3\%$ and $74.7\%$ at $\lambda=5.65$ and $3.5$, respectively, compared with the analytic $60.2\%$ and $71.7\%$. We use the same analytic convention for the downsampling curves.

\textbf{Latency.}
We time dense, DVSP, bidirectional, and read-only EVA-02 models with a shared C++ implementation using CuTe. The two-pass models share a fused coarse pass. Variable-length offsets remain on the GPU. Unpadded fused stages require grid lengths divisible by 128, so we omit timings for incompatible resolutions. On B, the second pass falls from $23.2$ to $11.5$ ms with reuse. On L, it falls from $67.0$ to $31.0$ ms. Dense and read-only encoder times are $103.4$ and $29.4$ ms on B and $297.6$ and $71.9$ ms on L. In the separate session that timed dense $1024^2$ at $67.3$ ms, the two $1536^2$ detectors took $143.5$ and $69.4$ ms on B.

The resolution sweep in Figure~\ref{fig:latency_scaling} reports medians over five single-frame forwards after two warmups. The breakdown uses ten instrumented forwards after warming the device. In a separate B measurement, official CPU soft-NMS adds $11.1$--$12.0$ ms, bringing the dense and read-only totals to $192.3$ and $102.2$ ms ($1.88\times$). On RTX~3090, fused encoder speedups are $3.09\times$ and $3.81\times$ on B and L. With eager FlashAttention-2~\citep{dao2024flash2} they are $1.80\times$ and $2.44\times$. TITAN RTX throughput at batch eight improves by $2.2\times$ and $3.2\times$.

\textbf{Training cost.}
Training retains four virtual slots per parent, so the savings in inference time do not carry over to training. On four TITAN RTX GPUs the B model averages $22.11$ seconds per update ($5.68$ hours), compared with $21.60$ for the bidirectional model and $18.93$ for DVSP. At one image per device, the measured memory footprint is approximately $15.0$ GB at $1536^2$ and $18.6$ GB at $2048^2$.

\section{Task-Specific Routing on Matched Images}\label{app:selectivity}

\textbf{Training set and controls.}
We select COCO training images with at least one non-crowd person and at least one non-crowd car, bus, or truck. The person detector predicts one category and the FourWheel detector predicts three. We use the same 11,171 images, initialize from EVA-02-B, reset the region proposal network (RPN), and fine-tune the backbone. For PrefillViT-80 we use the same EVA-02-B checkpoint for routing and AP. We fine-tune this model on all 80 classes for one epoch with a trainable backbone ($\lambda=0.30$, Appendix~\ref{app:repro}) and filter predictions by category after inference.

We train the specialists for 931 updates (about ten epochs) with batch 120, FP16, 50 warmup steps, and learning-rate drops at updates 750 and 870. The task, backbone, and router learning rates are $10^{-4}$, $2\times10^{-5}$, and $10^{-3}$. We use layer decay $0.7$ and ramp the penalty from epoch 1.5 to 3. The default $\lambda$ is $0.3$. For the token-matched DVSP control we freeze the CNN trunk and raise $\lambda$ to $1.0$. We initialize the trainable MobileNetV3 trunk from Faster R-CNN, update all 82 weight tensors at $10^{-4}$, and keep batch normalization statistics fixed. The Block~6 control reads an earlier feature map while the same twelve blocks still produce the cache and outputs. Binary routing always uses $\alpha\geq0.5$.

\begin{table}[t]
\centering
\caption{\textbf{Detection accuracy on all 5,000 validation images.} Coarse denotes the fraction of unsplit parents. $^\star$Predictions filtered by category. The zero-shot condition forces all parents to stay coarse as a diagnostic.}
\label{tab:app_task_acc}
{\scriptsize
\setlength{\tabcolsep}{1.8pt}
\begin{adjustbox}{max width=\columnwidth}
\begin{tabular}{@{}lccccc@{}}
\toprule
Task / Model & Tokens & Coarse \% & Box AP & $\text{AP}_{S}$ & Mask AP \\
\midrule
Person $\cdot$ Zero-shot ($\alpha=0$) & 2,304.0 & 100.0\% & 43.63 & 3.76 & 34.65 \\
Person $\cdot$ Dense $768^{2}$ (all-coarse) & 2,304.0 & -- & 59.25 & 33.45 & 47.90 \\
Person $\cdot$ PrefillViT-80\textsuperscript{$\star$} & 2,859.5 & 91.96\% & 64.56 & 44.91 & 53.73 \\
Person $\cdot$ DVSP ($\lambda=1.0$, matched) & 2,538.8 & 96.60\% & 62.52 & 41.93 & 51.82 \\
Person $\cdot$ DVSP (trainable CNN) & 2,867.3 & 91.85\% & 64.45 & 44.81 & 53.75 \\
Person $\cdot$ DVSP (frozen, $\lambda=0.3$) & 3,058.1 & 89.09\% & 64.54 & 44.85 & 53.80 \\
Person $\cdot$ PrefillViT (Block~6) & 2,645.4 & 95.06\% & 64.57 & 45.17 & 54.05 \\
\rowcolor{oursfill}
\textbf{Person $\cdot$ PrefillViT (Block~12)} & \textbf{2,531.1} & \textbf{96.71\%} & \textbf{64.70} & \textbf{45.30} & \textbf{54.23} \\
Person $\cdot$ Dense $1536^{2}$ & 9,216.0 & -- & 65.23 & 45.53 & 54.60 \\
\midrule
4-Wheel $\cdot$ Zero-shot ($\alpha=0$) & 2,304.0 & 100.0\% & 45.15 & 6.91 & 41.57 \\
4-Wheel $\cdot$ Dense $768^{2}$ (all-coarse) & 2,304.0 & -- & 55.37 & 26.37 & 50.92 \\
4-Wheel $\cdot$ PrefillViT-80\textsuperscript{$\star$} & 2,859.5 & 91.96\% & 61.03 & 38.97 & 56.15 \\
4-Wheel $\cdot$ DVSP ($\lambda=1.0$, matched) & 2,450.7 & 97.88\% & 58.79 & 36.68 & 54.25 \\
4-Wheel $\cdot$ DVSP (trainable CNN) & 2,684.4 & 94.50\% & 60.32 & 37.88 & 55.53 \\
4-Wheel $\cdot$ DVSP (frozen, $\lambda=0.3$) & 2,863.5 & 91.91\% & 60.78 & 39.70 & 56.04 \\
4-Wheel $\cdot$ PrefillViT (Block~6) & 2,547.5 & 96.48\% & 61.12 & 39.86 & 56.44 \\
\rowcolor{oursfill}
\textbf{4-Wheel $\cdot$ PrefillViT (Block~12)} & \textbf{2,393.3} & \textbf{98.71\%} & \textbf{61.23} & \textbf{40.56} & \textbf{56.17} \\
4-Wheel $\cdot$ Dense $1536^{2}$ & 9,216.0 & -- & 61.35 & 39.70 & 56.57 \\
\bottomrule
\end{tabular}
\end{adjustbox}}
\end{table}

\textbf{Accuracy relative to an entirely coarse grid.}
Disabling Pass~2 at test time leaves a detector that learned to rely on refinement. This exaggerates the cost of a coarse grid. A stronger reference trains a dense $768^2$ detector from the outset with the same 2,304 tokens. We measure how much of the Box AP gap between dense $768^2$ and $1536^2$ each specialist recovers (Table~\ref{tab:app_task_acc}). With just 227 and 89 extra tokens on average, PrefillViT recovers $91.1\%$ for people and $98.0\%$ for vehicles. Token-matched DVSP recovers $54.7\%$ and $57.2\%$. This comparison measures the value of the final spatial partition at similar token counts. Layer costs differ (Appendix~\ref{app:complexity}).

\textbf{Agreement across training seeds.}
We hold the person model fixed and train FourWheel twice (seeds 20261009 and 20261010). Their Box AP scores are $61.23$ and $61.18$. Write $P,V_1,V_2$ for the three binary refinement masks on an image, and $J$ for mask IoU, taking $J=1$ for two empty masks. On the same 470 validation images, the mean of $J(V_1,V_2)$ is $0.847$. The means of $J(P,V_1)$ and $J(P,V_2)$ are $0.231$ and $0.228$. We compute the paired difference
\begin{equation}
 D=J(V_1,V_2)-\tfrac12[J(P,V_1)+J(P,V_2)].
\end{equation}
The within-task advantage holds on 468 of 470 images, so a few scenes with exceptionally low cross-task overlap cannot explain it. The mean difference is $0.617$ (95\% percentile interval $[0.603,0.631]$ from 10,000 paired image resamples). This interval measures variation across images for fixed checkpoints. Only FourWheel has a second seed.

\begin{table}[t]
\centering
\caption{\textbf{Overlap and ranking on 470 shared scenes.} P and FW denote Person and FourWheel. The intervals use 1,000 image bootstrap resamples. AUROC and $r_s$ use continuous scores.}
\label{tab:app_deconfound_iou}
{\scriptsize
\setlength{\tabcolsep}{1.7pt}
\begin{adjustbox}{max width=\columnwidth}
\begin{tabular}{@{}lcccccc@{}}
\toprule
Router & $\rho$ (P/FW) & IoU [95\% CI] & Excess & $\kappa$ & $r_s$ & AUROC \texttt{(P/FW)} \\
\midrule
DVSP (frozen CNN) & \texttt{.161/.136} & 0.615 \texttt{[.606,.625]} & 0.535 & 0.715 & 0.672 & \texttt{.554/.582} \\
DVSP (trainable CNN) & \texttt{.125/.096} & 0.477 \texttt{[.465,.488]} & 0.420 & 0.592 & 0.480 & \texttt{.607/.629} \\
DVSP (matched $\lambda=1$) & \texttt{.061/.047} & 0.437 \texttt{[.424,.450]} & 0.410 & 0.574 & 0.594 & \texttt{.569/.593} \\
PrefillViT (Block~6) & \texttt{.097/.079} & 0.429 \texttt{[.415,.444]} & 0.385 & 0.546 & 0.429 & \texttt{.624/.634} \\
\rowcolor{oursfill}
\textbf{PrefillViT (Block~12)} & \textbf{.070/.050} & \textbf{0.231 [.217,.245]} & \textbf{0.206} & \textbf{0.319} & \textbf{0.072} & \textbf{.721/.752} \\
\bottomrule
\end{tabular}
\end{adjustbox}}
\end{table}

\textbf{Spatial metrics.}
For each image we compute IoU and Cohen's $\kappa$ on the $48\times48$ parent grid. If $p$ and $v$ are the two split fractions, independent selections give a reference IoU of $pv/(p+v-pv)$. We subtract this reference before averaging to obtain excess IoU (Table~\ref{tab:app_deconfound_iou}). The mean paired IoU difference between token-matched DVSP and full-depth PrefillViT is $0.206$ (95\% interval $[0.195,0.217]$).

For target and distractor fine rates we pool parent cells inside annotated boxes across images, excluding padding and cells shared by the groups. AUROC compares the same sets within each image containing both, then averages over images. Spearman correlation $r_s$ compares the two detectors' scores over the union of both groups' boxes. Full-depth PrefillViT gives nearly unrelated rankings across tasks ($r_s=0.072$), whereas trainable DVSP retains a common preference for some locations ($r_s=0.480$). The difference in masks thus extends to the ordering of cells before the binary decision.

\textbf{Proposal recall and object size.}
Even detectors with weakly selective routing can reject distractors later. On the first 100 shared images, the specialists' top 100 proposals cover $94.1$--$98.0\%$ of targets and just $2.0$--$5.6\%$ of distractors at IoU $0.5$. The distinction is when the detector learns to ignore an object. Only an early decision can save its fine token updates.

Object size limits this selectivity. For medium objects, PrefillViT refines $96.0\%$ of person centers versus $29.4\%$ of non-overlapping vehicle distractor centers in the person task. The vehicle task gives $90.7\%$ versus $11.0\%$. Both models frequently refine distractors narrower than 16 pixels on the input canvas. Such objects occupy less than half a parent along their short side, so one refinement decision can cover both the object and its surroundings.

\begin{table}[t]
\centering
\caption{\textbf{Images without an annotated target.} The person detector sees 237 images with vehicles but no people. The vehicle detector sees 2,223 images with people but no vehicles. Zero-fine is the percentage of images with no splits. DFR and BFR measure refinement inside and outside distractor boxes.}
\label{tab:app_task_stress}
{\scriptsize
\setlength{\tabcolsep}{2.2pt}
\begin{adjustbox}{max width=\columnwidth}
\begin{tabular}{@{}lcccc@{}}
\toprule
Arm & Tokens & Zero-fine & DFR & BFR \\
\midrule
APT (on 4-wheel-only) & 3,360.1 & 0.00\% & 55.7\% & 41.2\% \\
PrefillViT-80 (on 4-wheel-only) & 2,817.4 & 0.00\% & 19.9\% & 7.8\% \\
DVSP $\cdot$ Person ($\lambda=0.3$) & 3,097.1 & 0.00\% & 30.4\% & 12.1\% \\
DVSP $\cdot$ Person (trainable) & 2,951.0 & 0.00\% & 25.3\% & 9.77\% \\
DVSP $\cdot$ Person ($\lambda=1.0$) & 2,553.2 & 0.00\% & 10.5\% & 3.55\% \\
PrefillViT $\cdot$ Person (Block~6) & 2,701.9 & 0.00\% & 17.8\% & 5.39\% \\
\rowcolor{oursfill}
\textbf{PrefillViT $\cdot$ Person (Block~12)} & \textbf{2,480.4} & \textbf{3.38\%} & \textbf{9.15\%} & \textbf{2.03\%} \\
\midrule
APT (on person-only) & 3,188.5 & 0.05\% & 45.3\% & 38.4\% \\
PrefillViT-80 (on person-only) & 2,956.2 & 0.09\% & 20.8\% & 9.1\% \\
DVSP $\cdot$ 4-Wheel ($\lambda=0.3$) & 2,892.9 & 0.00\% & 16.2\% & 9.6\% \\
DVSP $\cdot$ 4-Wheel (trainable) & 2,702.7 & 0.18\% & 10.5\% & 6.7\% \\
DVSP $\cdot$ 4-Wheel ($\lambda=1.0$) & 2,456.9 & 3.01\% & 4.04\% & 2.57\% \\
PrefillViT $\cdot$ 4-Wheel (Block~6) & 2,563.2 & 4.27\% & 6.77\% & 4.40\% \\
\rowcolor{oursfill}
\textbf{PrefillViT $\cdot$ 4-Wheel (Block~12)} & \textbf{2,359.8} & \textbf{30.54\%} & \textbf{1.18\%} & \textbf{1.09\%} \\
\bottomrule
\end{tabular}
\end{adjustbox}}
\end{table}

\textbf{Images with one group absent.}
The vehicle detector treats many people much like background when no vehicle is annotated. Its refinement rates inside and outside person boxes differ by about a tenth of a percentage point (Table~\ref{tab:app_task_stress}). The tendency to skip refinement also persists with a second seed, which leaves $32.8\%$ of person-only images entirely coarse. Here absence refers to annotated targets. Other COCO categories may be present.

\textbf{Scores near the decision threshold.}
Few decisions depend on scores near the fixed cutoff. Across 707 person-task and 2,693 vehicle-task images, $0.79\%$ and $0.37\%$ of PrefillViT scores lie in $[0.4,0.6]$, compared with $3.53\%$ and $3.15\%$ for frozen-CNN DVSP. Most PrefillViT scores concentrate near the coarse endpoint, with $92.4\%$ and $97.2\%$ in $[-0.1,0.1]$.

\end{document}